\documentclass[letterpaper]{article} 
\usepackage{aaai2027}  
\nocopyright
\usepackage[hyphens]{url}  
\usepackage{graphicx} 
\usepackage{natbib}  
\usepackage{caption} 
\usepackage{algorithm}
\usepackage{algorithmic}
\usepackage{thmtools, thm-restate}

\usepackage{newfloat}
\usepackage{listings}
\DeclareCaptionStyle{ruled}{labelfont=normalfont,labelsep=colon,strut=off} 
\floatstyle{ruled}
\newfloat{listing}{tb}{lst}{}
\floatname{listing}{Listing}

\usepackage{booktabs}

\usepackage{tikz}
\usetikzlibrary{decorations.pathreplacing, matrix, positioning, fit, calc, backgrounds, arrows.meta, math}
\usepackage{amsmath}
\usepackage{amssymb}
\usepackage{amsthm}
\usepackage{mathtools}
\usepackage{colonequals} 
\usepackage{stmaryrd} 
\usepackage{subcaption}
\usepackage{xparse}
\usepackage{makecell}
\usepackage{multirow}

\definecolor{ForestGreen}{cmyk}{0.91,0,0.88,0.12}
\definecolor{RoyalBlue}{cmyk}{1,0.50,0,0}
\definecolor{BrickRed}{cmyk}{0,0.89,0.94,0.28}

\newcommand{\term}{\mathsf{t}}
\newcommand{\dom}{\mathcal{D}}
\newcommand{\ldom}{\mathcal{D}_{lat}}
\newcommand{\pred}{\mathsf{k}}
\newcommand{\cons}{\mathsf{c}}
\newcommand{\var}{\mathsf{X}}
\newcommand{\world}{\omega}

\newcommand{\head}{\mathsf{h}}
\newcommand{\body}{\mathsf{b}}
\newcommand{\fact}{\mathsf{a}}
\newcommand{\queryatom}{\mathsf{q}}

\newcommand{\lrule}{\mathsf{r}}
\newcommand{\program}{\mathcal{P}}
\newcommand{\facts}{\mathcal{F}}
\newcommand{\rules}{\mathcal{R}}
\newcommand{\plabel}{p_\facts}

\newcommand{\base}{\mathcal{B}}
\newcommand{\model}{\mathcal{M}}

\newcommand{\tensor}{\mathbf{K}}

\newcommand{\psf}{\mathsf{p_a}}

\newcommand{\factorrel}[1]{\mathsf{f_{#1}}}
\newcommand{\factorrell}[2]{\mathsf{f_{#1}^{#2}}}

\DeclareMathOperator{\Prob}{Pr}

\newtheorem{definition}{Definition}
\newtheorem{prgrm}{Program}
\newtheorem{theorem}{Theorem}
\newtheorem{lemma}{Lemma}
\newtheorem{example}{Example}

\title{Tractable Probabilistic Datalog Using Low-Rank Tensor Factorizations}
\author{
    Rik Adriaensen\textsuperscript{\rm 1},
    Jaron Maene\textsuperscript{\rm 1},
    Luc De Raedt\textsuperscript{\rm 1,\rm 2}
}
\affiliations{
    \textsuperscript{\rm 1} Department of Computer Science and Leuven.AI, KU Leuven, Belgium \\
    \textsuperscript{\rm 2} Center for Applied Autonomous Systems, Örebro University, Sweden\\
    \{rik.adriaensen, jaron.maene, luc.deraedt\}@kuleuven.be\\
}

\begin{document}

\maketitle

\begin{abstract}
Probabilistic logic programs offer a principled framework for formal reasoning on probabilistic relations. However, inference corresponds to weighted model counting, which is $\#P$-hard, restricting these programs to small relations. We describe low-rank probabilistic Datalog (LoRaLog), a tractable fragment of probabilistic Datalog that models relations with low-rank Boolean tensor factorizations rather than materializing them fully. We show that inference in a LoRaLog program requires a circuit only linear in the domain size, tightening and extending the previously known polynomial bound of TractOR on rank-$1$ factorizations. We then formalize three limitations of this fragment: (1) the complexity bound remains exponential in the factorization rank,
(2) not all logically inequivalent formulas remain distinguishable, and (3) a low-rank program can express only a restricted set of marginal probabilities. We prove that an ensemble of LoRaLog programs combined with a noisy-or mitigates the first and last limitations compared to the average of rank-$1$ factorizations proposed by TractOR, which only mitigates the first. Finally, we present experiments on large probabilistic relations that support our theoretical tractability and expressivity results.
\end{abstract}

\begin{links}
     \link{Code}{https://github.com/ML-KULeuven/loralog}
\end{links}

\section{Introduction}\label{sec:introduction}
Probabilistic logic programming (PLP) \citep{deraedt2015plp} provides a principled framework for logical reasoning with uncertainty. 
However, probabilistic logical inference reduces to weighted model counting \citep{fierens2015inference}, which is $\#P$-hard \citep{valiant1979complexitywmc} and NP-hard to approximate within a constant factor \citep{roth1996hardnesssampling}. This intractability restricts PLP to small-scale problems, leaving tasks such as uncertain knowledge graphs largely out of reach.

For example, Program \ref{program:likes} models the probabilistic relations $\mathsf{knows}$ and $\mathsf{likes}$ between four people, $\mathsf{\text{(}a\text{)}nn}$, $\mathsf{\text{(}b\text{)}ob}$, $\mathsf{\text{(}c\text{)}harlie}$ and $\mathsf{\text{(}d\text{)}aisy}$ using the probabilities $\mathsf{p_1}$ to $\mathsf{p_{32}}$ and Figure \ref{fig:knows_likes} shows a potential instantiation of these probabilities modeling two groups of friends. The rules in the program derive two new relations: $\mathsf{q(A,B)}$ holds when $\mathsf{A}$ knows someone who likes $\mathsf{B}$, and $\mathsf{p3(A,B)}$ holds when $\mathsf{A}$ knows someone who knows someone who knows $\mathsf{B}$. Computing the probability of $\mathsf{p3(a, b)}$ in this program is $\#P$-hard and therefore becomes intractable as the number of people grows.

\begin{prgrm}\label{program:likes}
\[
\renewcommand{\arraystretch}{1.3}
\begin{array}{@{}l@{}}
\mathsf{p_{1}:: knows(a, a).~p_{2}:: knows(a, b).~\dots~p_{16}:: knows(d, d).}\\
\mathsf{p_{17}:: likes(a, a).~p_{18}:: likes(a, b).~\dots~p_{32}:: likes(d, d).}\\
\begin{array}{@{}l@{}l@{}}
\mathsf{q(A,B)}  & {}\colonminus \mathsf{knows(A,X), likes(X,B).}\\
\mathsf{p3(A,B)} & {}\colonminus \mathsf{knows(A,X), knows(X,Y), knows(Y,B).}
\end{array}
\end{array}
\]
\end{prgrm}

While this is a simple example, large probabilistic relations and intractable queries appear in various applications such as probabilistic databases \citep{suciu2022probabilistic_dbs} and uncertain knowledge graphs \citep{chen2019ukge}. 

Fortunately, not all queries on a probabilistic logic program are $\#P$-hard. For instance, the probability of $\mathsf{q(a,b)}$ can be computed in time linear in the number of people in the program. The difference is that the computation of $\mathsf{q(a,b)}$ can be decomposed, but the computation of $\mathsf{p3(a,b)}$ cannot. However, non-decomposable queries, such as $\mathsf{p3(a,b)}$, can be made decomposable by replacing higher-arity relations with unary ones \citep{friedman2020tractor}, which amounts to a rank-$1$ tensor factorization.

\tikzset{
  rex/.style={scale=0.5,x=0.6cm,y=0.6cm,node distance=8mm,
    cell/.style={draw=black!70,line width=0.4pt,minimum size=0.6cm,inner sep=0pt,transform shape},
    lbl/.style={font=\fontsize{8}{9}\selectfont,text height=1.6ex,text depth=0.4ex},
    paren/.style={inner sep=0pt,transform shape,anchor=center}}}
\newcommand{\lpar}{$\left(\rule[-1.05cm]{0pt}{2.4cm}\right.$}
\newcommand{\rpar}{$\left.\rule[-1.05cm]{0pt}{2.4cm}\right)$}

\newcommand{\gmat}[2][\v]{\edef\rexlist{#2}\foreach \r/\c/\v in \rexlist%
  {\pgfmathsetmacro\vv{100-100*(#1)}\node[cell,fill=ForestGreen!\vv!white] at (\c,-\r){};}}
\newcommand{\gcol}[1]{\edef\rexlist{#1}\foreach \r/\v in \rexlist%
  {\pgfmathsetmacro\vv{100-100*\v}\node[cell,fill=ForestGreen!\vv!white] at (0,-\r){};}}
\newcommand{\grow}[1]{\edef\rexlist{#1}\foreach \c/\v in \rexlist%
  {\pgfmathsetmacro\vv{100-100*\v}\node[cell,fill=ForestGreen!\vv!white] at (\c,0){};}}
\newcommand{\Mfull}{%
  0/0/0.1,0/1/0.15,0/2/0.8,0/3/1.0,%
  1/0/0.15,1/1/0.072,1/2/0.2296,1/3/0.24,%
  2/0/0.8,2/1/0.2296,2/2/0.095,2/3/0.15,%
  3/0/1.0,3/1/0.24,3/2/0.15,3/3/0.05}
\newcommand{\Mrankone}{%
  0/0/0.1,0/1/0.15,0/2/0.8,0/3/1.0,%
  1/0/0.15,1/1/0.2,1/2/0.82,1/3/1.0,%
  2/0/0.8,2/1/0.82,2/2/0.95,2/3/1.0,%
  3/0/1.0,3/1/1.0,3/2/1.0,3/3/1.0}
\newcommand{\uA}{0/0.1,1/0.2,2/0.8,3/1.0}
\newcommand{\vA}{0/0.05,1/0.1,2/0.8,3/1.0}
\newcommand{\uB}{0/1.0,1/0.2,2/0.1,3/0.05}
\newcommand{\vB}{0/1.0,1/0.2,2/0.1,3/0.05}

\ifdefined\rexwidth\else\newlength{\rexwidth}\fi\setlength{\rexwidth}{7.5cm}
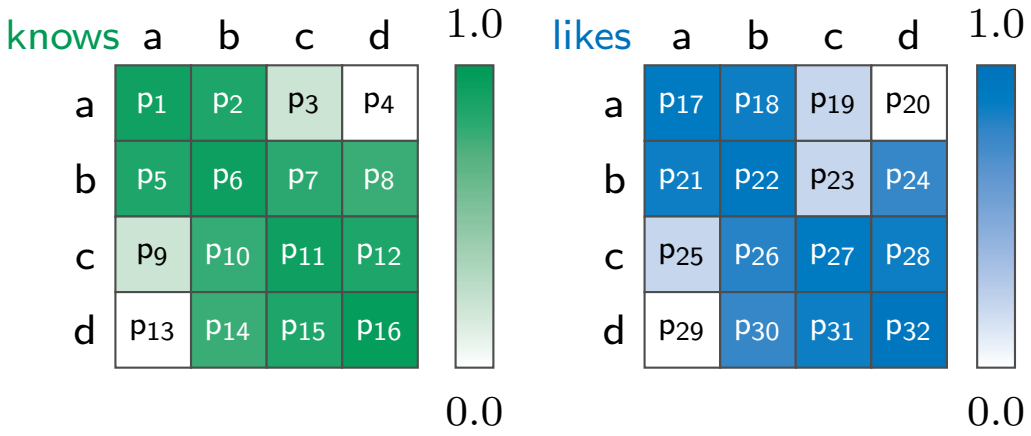
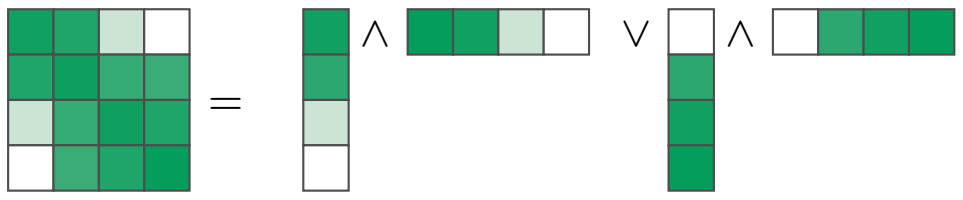
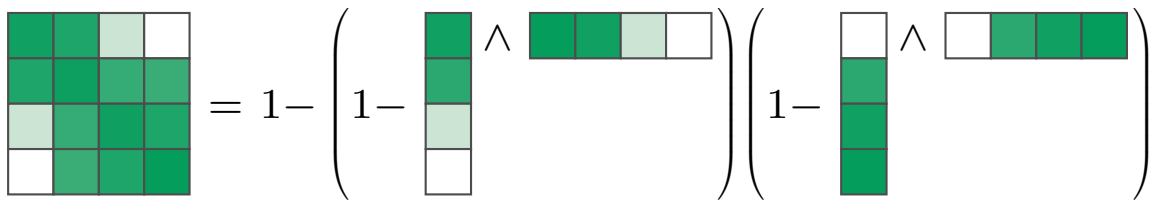
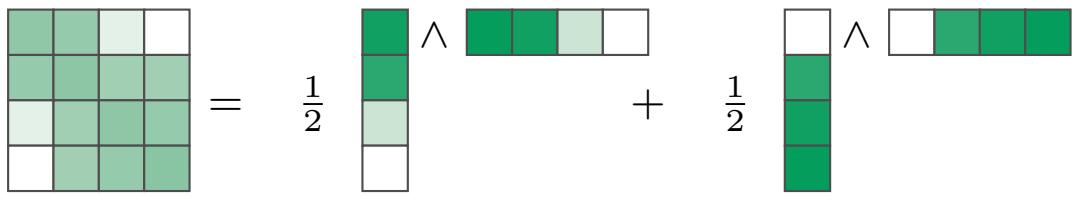
\begin{figure}[t]
\begin{subfigure}[b]{\linewidth}
\centering
\def\S{1}%
\begin{tikzpicture}[scale=\S,
  x=0.5cm,y=0.5cm,
  cell/.style={draw=black!70,line width=0.4pt,minimum size=0.5cm,inner sep=0pt,transform shape},
  lbl/.style={font=\fontsize{8}{9}\selectfont,text height=1.6ex,text depth=0.4ex},
  plbl/.style={font=\fontsize{6}{7}\selectfont}]
\foreach \r/\c/\v/\i in {%
  0/0/0.1/1,0/1/0.15/2,0/2/0.8/3,0/3/1.0/4,%
  1/0/0.15/5,1/1/0.072/6,1/2/0.2/7,1/3/0.24/8,%
  2/0/0.8/9,2/1/0.2296/10,2/2/0.095/11,2/3/0.15/12,%
  3/0/1.0/13,3/1/0.24/14,3/2/0.15/15,3/3/0.05/16}
  {\pgfmathsetmacro\pc{100-100*\v}%
   \colorlet{cell}{ForestGreen!\pc!white}%
   \pgfmathsetmacro\txt{\v<0.5 ? "white" : "black"}%
   \node[cell,fill=cell,plbl,text=\txt] at (\c,-\r) {$\mathsf{p_{\i}}$};}
\foreach \c/\t in {0/a,1/b,2/c,3/d} \node[lbl] at (\c,0.9) {$\mathsf{\t}$};
\foreach \r/\t in {0/a,1/b,2/c,3/d} \node[lbl] at (-0.9,-\r) {$\mathsf{\t}$};
\node[lbl,text=ForestGreen] at (-1.2,0.9) {$\mathsf{knows}$};
\begin{scope}\selectcolormodel{cmyk}
  \shade[top color=ForestGreen,bottom color=white] (4.0,0.5) rectangle (4.5,-3.5);
\end{scope}
\draw[black!70,line width=0.4pt] (4.0,0.5) rectangle (4.5,-3.5);
\node[lbl,anchor=south] at (4.25,0.5)  {$1.0$};
\node[lbl,anchor=north] at (4.25,-3.5) {$0.0$};
\begin{scope}[shift={(7,0)}]
\foreach \r/\c/\v/\i in {%
  0/0/0.1/17,0/1/0.15/18,0/2/0.8/19,0/3/1.0/20,%
  1/0/0.15/21,1/1/0.072/22,1/2/0.8/23,1/3/0.24/24,%
  2/0/0.8/25,2/1/0.2/26,2/2/0.095/27,2/3/0.15/28,%
  3/0/1.0/29,3/1/0.24/30,3/2/0.15/31,3/3/0.05/32}
  {\pgfmathsetmacro\pc{100-100*\v}%
   \colorlet{cell}{RoyalBlue!\pc!white}%
   \pgfmathsetmacro\txt{\v<0.5 ? "white" : "black"}%
   \node[cell,fill=cell,plbl,text=\txt] at (\c,-\r) {$\mathsf{p_{\i}}$};}
\foreach \c/\t in {0/a,1/b,2/c,3/d} \node[lbl] at (\c,0.9) {$\mathsf{\t}$};
\foreach \r/\t in {0/a,1/b,2/c,3/d} \node[lbl] at (-0.9,-\r) {$\mathsf{\t}$};
\node[lbl,text=RoyalBlue] at (-1.2,0.9) {$\mathsf{likes}$};
\end{scope}
\begin{scope}\selectcolormodel{cmyk}
  \shade[top color=RoyalBlue,bottom color=white] (10.9,0.5) rectangle (11.4,-3.5);
\end{scope}
\draw[black!70,line width=0.4pt] (10.9,0.5) rectangle (11.4,-3.5);
\node[lbl,anchor=south] at (11.15,0.5)  {$1.0$};
\node[lbl,anchor=north] at (11.15,-3.5) {$0.0$};
\end{tikzpicture}
\caption{Probabilistic relations $\mathsf{knows}$ and $\mathsf{likes}$.}\label{fig:knows_likes}
\end{subfigure}
\begin{subfigure}[b]{\linewidth}
\centering
\makebox[\rexwidth][l]{%
\begin{tikzpicture}[rex]
  \coordinate (Zero) at (0,0);
  \coordinate (MC)   at (0,-1.5);
  \begin{scope}[local bounding box=M]\gmat{\Mfull}\end{scope}
  \node[lbl,right=0pt of M] (eq) {$=$};
  \coordinate[right=12pt of eq] (u1a);
  \begin{scope}[shift={(u1a |- Zero)}]
    \begin{scope}[local bounding box=U1]\gcol{\uA}\end{scope}\end{scope}
  \coordinate[right=5pt of U1] (t1);
  \node[lbl] at (t1 |- Zero) (times1) {$\land$};
  \coordinate[right=4pt of times1] (v1a);
  \begin{scope}[shift={(v1a |- Zero)}]
    \begin{scope}[local bounding box=V1]\grow{\vA}\end{scope}\end{scope}
  \coordinate[right=0pt of V1] (p1);
  \node[lbl,anchor=west] at ($(p1 |- Zero)+(5pt,0)$) (plus) {$\lor$};
  \coordinate[right=4pt of plus] (u2a);
  \begin{scope}[shift={(u2a |- Zero)}]
    \begin{scope}[local bounding box=U2]\gcol{\uB}\end{scope}\end{scope}
  \coordinate[right=5pt of U2] (t2);
  \node[lbl] at (t2 |- Zero) (times2) {$\land$};
  \coordinate[right=4pt of times2] (v2a);
  \begin{scope}[shift={(v2a |- Zero)}]
    \begin{scope}[local bounding box=V2]\grow{\vB}\end{scope}\end{scope}
\end{tikzpicture}}%
\caption{Rank-$2$ factorization.}\label{fig:re-ranktwo}
\end{subfigure}
\begin{subfigure}[b]{\linewidth}
\centering
\makebox[\rexwidth][l]{%
\begin{tikzpicture}[rex]
  \coordinate (Zero) at (0,0);
  \coordinate (MC)   at (0,-1.5);
  \begin{scope}[local bounding box=M]\gmat{\Mfull}\end{scope}
  \node[lbl,right=0pt of M] (eq) {$=$};
  \node[lbl,right=-4pt of eq] (outer) {$1-$};
  \node[paren,right=-4pt of outer] (lp1) {\lpar};
  \node[lbl,right=-4pt of lp1] (one1) {$1-$};
  \coordinate[right=4pt of one1] (u1a);
  \begin{scope}[shift={(u1a |- Zero)}]
    \begin{scope}[local bounding box=U1]\gcol{\uA}\end{scope}\end{scope}
  \coordinate[right=5pt of U1] (t1);
  \node[lbl] at (t1 |- Zero) (times1) {$\land$};
  \coordinate[right=4pt of times1] (v1a);
  \begin{scope}[shift={(v1a |- Zero)}]
    \begin{scope}[local bounding box=V1]\grow{\vA}\end{scope}\end{scope}
  \node[paren] at ($(V1.east |- MC)+(6pt,0)$) (rp1) {\rpar};
  \node[paren,right=0pt of rp1] (lp2) {\lpar};
  \node[lbl,right=-4pt of lp2] (one2) {$1-$};
  \coordinate[right=4pt of one2] (u2a);
  \begin{scope}[shift={(u2a |- Zero)}]
    \begin{scope}[local bounding box=U2]\gcol{\uB}\end{scope}\end{scope}
  \coordinate[right=5pt of U2] (t2);
  \node[lbl] at (t2 |- Zero) (times2) {$\land$};
  \coordinate[right=4pt of times2] (v2a);
  \begin{scope}[shift={(v2a |- Zero)}]
    \begin{scope}[local bounding box=V2]\grow{\vB}\end{scope}\end{scope}
  \node[paren] at ($(V2.east |- MC)+(6pt,0)$) (rp2) {\rpar};
\end{tikzpicture}}%
\caption{Noisy-or of two rank-$1$ factorizations.}\label{fig:re-noisyor}
\end{subfigure}
\begin{subfigure}[b]{\linewidth}
\centering
\makebox[\rexwidth][l]{%
\begin{tikzpicture}[rex]
  \coordinate (Zero) at (0,0);
  \coordinate (MC)   at (0,-1.5);
  \begin{scope}[local bounding box=M]\gmat[0.5*\v+0.5]{\Mfull}\end{scope}
  \node[lbl,right=0pt of M] (eq) {$=$};
  \node[lbl,right=3pt of eq] (w1) {$\tfrac{1}{2}$};
  \coordinate[right=7pt of w1] (u1a);
  \begin{scope}[shift={(u1a |- Zero)}]
    \begin{scope}[local bounding box=U1]\gcol{\uA}\end{scope}\end{scope}
  \coordinate[right=5pt of U1] (t1);
  \node[lbl] at (t1 |- Zero) (times1) {$\land$};
  \coordinate[right=4pt of times1] (v1a);
  \begin{scope}[shift={(v1a |- Zero)}]
    \begin{scope}[local bounding box=V1]\grow{\vA}\end{scope}\end{scope}
  \coordinate[right=0pt of V1] (p1);
  \node[lbl] at (p1 |- MC) (plus) {$+$};
  \node[lbl,right=3pt of plus] (w2) {$\tfrac{1}{2}$};
  \coordinate[right=7pt of w2] (u2a);
  \begin{scope}[shift={(u2a |- Zero)}]
    \begin{scope}[local bounding box=U2]\gcol{\uB}\end{scope}\end{scope}
  \coordinate[right=5pt of U2] (t2);
  \node[lbl] at (t2 |- Zero) (times2) {$\land$};
  \coordinate[right=4pt of times2] (v2a);
  \begin{scope}[shift={(v2a |- Zero)}]
    \begin{scope}[local bounding box=V2]\grow{\vB}\end{scope}\end{scope}
\end{tikzpicture}}%
\caption{Average of two rank-$1$ factorizations.}\label{fig:re-mixture}
\end{subfigure}

\caption{Illustration of a possible rank-$2$ factorization as well as a noisy-or and average ensemble of rank-$1$ factorizations.}\label{fig:running-example}
\end{figure}

In this paper, we describe \emph{low-rank probabilistic Datalog} (LoRaLog), a fragment of PLP that allows computing the probability of any query with a circuit linear in the domain size by modeling relations using low-rank tensor factorizations instead of fully materializing them. In practice, modeling a relation with a rank-$r$ factorization means adding $r$ rules (e.g., $\mathsf{knows(X,Y) \colonminus \factorrel{1}(X,i),\factorrel{2}(Y,i).}$ with $\mathsf{i} \in \{\mathsf{1}, \dots, \mathsf{r}\}$) that define the probabilistic relations in terms of a new set of latent unary relations. Any query asked over this program can then be rewritten in terms of the unary relations and is therefore tractable to compute, unlocking logical reasoning on large low-rank probabilistic relations.

This fragment of PLP inevitably has its limitations. First, while tractable in the size of the domain, the complexity bound on query answering remains exponential in the rank $r$ of the factorization, limiting $r$ to small values in practice. Second, a low-rank factorization can only model a subset of possible probabilistic relations. For example, Figure \ref{fig:re-ranktwo} shows that $\mathsf{knows}$ consists of two \emph{tiles} and cannot be modeled using a rank-$1$ factorization. To mitigate this, we consider ensembles of low-rank programs which we combine using a noisy-or, as shown in Figure \ref{fig:re-noisyor}. We prove this is able to express any probabilistic relation given enough components in the ensemble, although the computed probability of complex queries answered over these ensembles is only a lower bound on the true value. We compare our approach to TractOR \citep{friedman2020tractor}, which instead proposed mixtures of rank-$1$ factorizations that have less expressive marginals, see Figure \ref{fig:re-mixture}.

Concretely, we make four contributions summarized in Table \ref{fig:summary}. First, we describe LoRaLog and show that query answering requires a circuit only linear in the domain size when modeling relations with bounded-rank tensor factorizations (Theorem \ref{thm:linear_loralog}), tightening and extending TractOR's previous bound. Second, we formalize three limitations: (1) the complexity bound remains exponential in the rank (Theorem \ref{thm:linear_loralog}), (2) collapse of logical equivalence classes (Theorem \ref{thm:equivalence}), and (3) inexpressible sets of marginal distributions (Theorem \ref{thm:marginal_polytope}). Third, we show that ensembles of low-rank programs combined with a noisy-or improve the first and third limitations (Theorem \ref{thm:equal_nor}), while averages of rank-$1$ factorizations only improve the first. Finally, we show that the marginals computed by an ensemble are a lower bound on the true value (Theorem \ref{thm:ineq_nor_avg}).

\begin{table}[b]
\centering
{\small
\setlength{\tabcolsep}{4pt}
\begin{tabular}{l ccc}
\toprule
 & \makecell{Tractable\\ in number\\ of tiles ~ \\} & \makecell{Full logical\\equivalence\\
  (Theorem \ref{thm:equivalence})} & \makecell{Expressive \\ marginals \\
 (Theorem \ref{thm:marginal_polytope})}  \\
\midrule
Low-rank program  & $\times$  & $\times$ & $\times$ \\
Average ensemble  & \checkmark & $\times$   & $\times$ \\
Noisy-or ensemble & \checkmark & $\times$ & \checkmark  \\
\bottomrule
\end{tabular}
\begin{align*}
\text{Theorem~\ref{thm:linear_loralog}:} \quad & \forall \queryatom \in \base: \text{there exists a circuit of} \\
~&\text{size~}\mathcal{O}(r\lvert \dom \rvert 2^{r^v\lvert \varphi_\queryatom \rvert})\text{~computing $\Prob_r(\queryatom)$.}\\
\text{Theorem~\ref{thm:equal_nor}:} \quad & \forall \queryatom \in \facts: 
\Prob_{rk}(\queryatom) = \Prob^k_{r,\mathrm{n\text{-}or}}(\queryatom). \\
\text{Theorem~\ref{thm:ineq_nor_avg}:} \quad &  \forall \queryatom \in \base : \Prob_{rk}(\queryatom)
\geq
\Prob^k_{r,\mathrm{n\text{-}or}}(\queryatom)
\geq
\Prob^k_{r,\mathrm{avg}}(\queryatom).
\end{align*}
}
\caption{Summary of main theoretical results.}
\label{fig:summary}
\end{table}

\section{Preliminaries}\label{sec:preliminaries}

In this section, we provide the necessary background on probabilistic Datalog, UCQs and OBDDs. 

\paragraph{Datalog.}
A \emph{term} $\term$ is either a constant $\cons$ or a variable $\var$. An \emph{atom} has the form $\pred(\bar \term)$, where $\pred/m$ is a predicate of arity $m$, and $\bar\term = \term_1,\dots,\term_m$ are its arguments. A \emph{rule} is an expression of the form $\head \colonminus \body_1, \dots, \body_n.$, where $\head$ is an atom called the \emph{head}, and $\body_1, \dots, \body_n$ are atoms forming the \emph{body}. The rule states that the head is true whenever all body atoms are true. An expression (term, atom, or rule) is \emph{ground} if it does not contain variables. A \emph{fact} is a ground rule with an empty body representing an atom that is unconditionally true.

A \emph{Datalog program} $\program$ is a pair $(\facts, \rules)$, where $\facts$ is a set of facts and $\rules$ is a set of rules with non-empty bodies. The set of all constants occurring in a program is called the \emph{domain} $\dom$.
In this paper, we assume that there is no negation or recursion in the rule set $\rules$ and that the predicates occurring in $\facts$, denoted $\mathrm{Pred}(\facts)$, do not occur in the heads of rules.

The \emph{Herbrand base} $\base$ is the set of all possible ground atoms formed using predicates in the program and constants in the domain.
A \emph{(Herbrand) interpretation} is a set of ground atoms that are considered true; all other ground atoms are considered false. The interpretation of a predicate is called a \emph{relation} and is denoted with the same symbol as the predicate. A ground rule $\lrule$ is \emph{satisfied} by an interpretation if either the body is false or the head is true. A non-ground rule is satisfied if all its ground instances are satisfied. 
An interpretation is a \emph{(Herbrand) model} of a program if it satisfies all its rules. The \emph{least model} $\model(\program)$ is the unique model that is a subset of all other models \citep{vanemden1976semantics}. A \emph{query atom} $\queryatom$ is always ground and is \emph{entailed by} a program $\program$, denoted $\program \models \queryatom$, if $\queryatom \in \model(\program)$. 

\paragraph{Probabilistic Datalog.}
Probabilistic Datalog \citep{fuhr1995probabilisticdatalog} extends Datalog with a distribution over interpretations via probabilistic facts. 
A \emph{probabilistic fact} $\mathsf{\psf :: \fact}$ is a ground fact $\fact$ with an associated probability $\psf \in [0,1]$.
A \emph{probabilistic Datalog program} is a triple ($\facts$, $\rules$, $\plabel$) with $\facts$ and $\rules$ as before and $\plabel : \facts \to [0,1]$ a function labeling each fact $\fact \in \facts$ with a probability such that $\mathsf{p_\fact} = \plabel(\fact)$.

Each probabilistic fact corresponds to an independent Bernoulli variable. 
This induces a distribution over subsets of facts $\world \subseteq \facts$ called \emph{(possible) worlds}, defined as follows.

\begin{equation} \label{eq:distr_pw}
    \Prob(\world ;\plabel) = \prod_{\fact \in \world} \plabel(\fact)\prod_{\fact \in \facts \setminus \world} (1 - \plabel(\fact))
\end{equation}

The \emph{marginal probability} $\Prob(\queryatom ; \plabel)$ of a ground query atom $\queryatom$ is defined under the \emph{distribution semantics} \citep{sato1995distributionsemantics} as the probability that it is entailed by the program $\world \cup \rules$, where the worlds $\world$ are distributed according to $\plabel$. The Iverson brackets $\llbracket . \rrbracket$ used below equal 1 if the enclosed condition holds and 0 otherwise.

\begin{equation}
    \Prob(\queryatom;\plabel) = \sum_{\world \subseteq \facts} \llbracket \world \cup \rules \models \queryatom \rrbracket \Prob(\world;\plabel)
    \label{eq:succes_prob}
\end{equation}

We omit $\plabel$ when it is clear from context. The typical inference approach \citep{fierens2015inference} is to find a Boolean \emph{query formula} $\varphi_\queryatom$ over the facts $\facts$ whose models are exactly the worlds $\world$ in which $\world \cup \rules \models \queryatom$. The marginal probability then equals the weighted model count (WMC) of this formula with weights $\Prob(\world)$. The complexity of computing the WMC of a formula as a function of the number of probabilistic facts $\lvert \facts \rvert$ is called its \emph{data complexity}.

\paragraph{UCQ.}
When the Datalog program does not contain negation or recursion, the query formula can be written as a union of conjunctive queries (UCQ). A UCQ is an expression defined by the following grammar:
\begin{equation} \label{eq:ucq_grammar}
    \mathsf{\varphi \coloneqq \pred(\bar \term) \mid \exists X: \varphi \mid \varphi \land \varphi \mid \varphi \lor \varphi},
\end{equation}
where $\pred(\bar \term)$ is an atom with variables and/or constants. We follow logic programming notation by replacing $\land$ with a comma and dropping $\exists$. For example,  $\varphi_\mathsf{p3(a,b)}$ from Program \ref{program:likes} can be written as
\begin{align} \label{eq:query_m_likes_p}
    \varphi_\mathsf{p3(a,b)} = \mathsf{knows(a,X), knows(X,Y), knows(Y,b).}
\end{align}

A UCQ is in disjunctive normal form (DNF) if it is written as a disjunction of conjunctive queries, each conjunctive query being an existentially quantified conjunction of atoms. Ranking rewrites a UCQ into an equivalent form that orders its variables and separates them from constants, as required by some results \citep{suciu2022probabilistic_dbs}.  We write $\lvert \varphi \rvert$ for the total number of atoms in the ranked DNF representation of $\varphi$.
 
 \citet{dalvi2013dichotomyucq} show that every UCQ either has polynomial data complexity (\emph{safe}) or is $\#P$-hard (\emph{unsafe}). One set of safe UCQs is the set of inversion-free UCQs described in \citet{jha2011kcmeetsdb}. It is known that they can be compiled into an Ordered Binary Decision Diagram (OBDD) \citep{bryant1986obbds} with a size that is linear in $\lvert \facts \rvert$, but potentially exponential in $\lvert \varphi \rvert$, i.e., $\mathcal{O}(\lvert \facts \rvert2^{\lvert \varphi \rvert})$. Another set of safe UCQs is the set of UCQs consisting only of unary relations.

\begin{theorem} \citep[Thm. 4]{friedman2020tractor} \label{thm:tractor}
    Suppose that $\varphi$ is a UCQ consisting only of unary relations. Then $\varphi$ is safe.
\end{theorem}
In other words, if all the facts in a probabilistic Datalog program are unary, any query on that program is safe. For this reason, \citet{friedman2020tractor} argue for approximating all relations with unary facts.

\paragraph{OBDD.}
Binary Decision Diagrams (BDDs) represent Boolean formulas as directed acyclic graphs where each node is labeled with a variable and has two outgoing edges, one where that variable is chosen to be false and one where it is true. The leaves are labeled with true or false. For OBDDs \citep{bryant1986obbds}, the order in which variables appear along a path down the graph is fixed. The size of an OBDD equals the number of nodes in the graph.

\section{Boolean Tensor Factorizations in Datalog} \label{sec:BTFs}
The previous section motivated decomposing relations into unary ones to guarantee tractability. This closely relates to Boolean tensor factorizations \citep{miettinen2011btf}, which decompose large Boolean tensors into smaller ones. In this section, we make this connection between tensor factorizations and Datalog concrete.

An $m$-ary relation $\pred$ over a domain $\dom$ can be represented as a \textit{Boolean tensor} $\tensor \in \mathbb{B}^{\lvert\dom\rvert \times \dots \times \lvert\dom\rvert}$ of \textit{order} $m$: a multidimensional array with all operations defined over the Boolean algebra. We call the $m$ dimensions of a tensor its \emph{modes}. Formally, for every tuple $\bar \cons \in \dom^{m}$ we have $\pred(\bar \cons) \;\Longleftrightarrow\; \tensor(\bar \cons) = 1$, where we index tensors directly with domain elements by assuming a fixed ordering of the domain.

A \emph{rank-$1$} Boolean tensor is an outer product of Boolean vectors. This rule expresses that $\tensor$ is a rank-$1$ tensor: 
\begin{equation} \label{eq:rank_one}
    \mathsf{\pred(X,Y,Z) \colonminus \factorrel{1}(X), \factorrel{2}(Y), \factorrel{3}(Z).}
\end{equation}
 The Boolean \emph{canonical polyadic} (CP) factorization decomposes a tensor into a disjunction of $r$ rank-$1$ component tensors, where $r$ is the Boolean \emph{rank}\footnote{We simply write rank for the remainder of the paper, which is not to be confused with the real-valued rank of a tensor.} of the factorization. The Datalog rules 
 \begin{align}
&\mathsf{\pred(X,Y,Z) \colonminus \factorrel{1}(X,1), \factorrel{2}(Y,1), \factorrel{3}(Z,1).} \\
&\mathsf{\pred(X,Y,Z) \colonminus \factorrel{1}(X,2), \factorrel{2}(Y,2), \factorrel{3}(Z,2).}
 \end{align}
express that $\tensor$ is a rank-2 tensor and $\pred$ a rank-2 relation.
The numbers in the second argument position of the new predicates $\factorrel{n}$ with $\mathsf{n} \in \{\mathsf{1}, \dots, \mathsf{m}\}$ are not part of the original domain. We call $\ldom = \{\mathsf{1}, \dots, \mathsf{r}\}$ the \emph{latent domain} where $\mathsf{r}$ is the rank of the factorization. We call a variable ranging over the latent domain a latent variable. The two rules from before can be rewritten as a single rule where the variable $\mathsf{I}$ ranges over the latent domain containing two elements.
\begin{equation} \label{eq:cp}
    \mathsf{\pred(X,Y,Z) \colonminus \factorrel{1}(X,I), \factorrel{2}(Y,I), \factorrel{3}(Z,I).}
\end{equation}

\begin{example}
Consider a possible $\mathsf{knows}$ relation from Program \ref{program:likes}:
\begin{align*}
\pred = \{& \mathsf{(a,a), (a,b), (b,a), (b,b), (b,c), (b,d),} \\
& \mathsf{(c,b), (c,c), (c,d), (d,b), (d,c),  (d,d)}\}.
\end{align*} 
The rank-2 Boolean CP factorization of this relation is shown in Figure \ref{fig:tiling} as a program and using tensors.
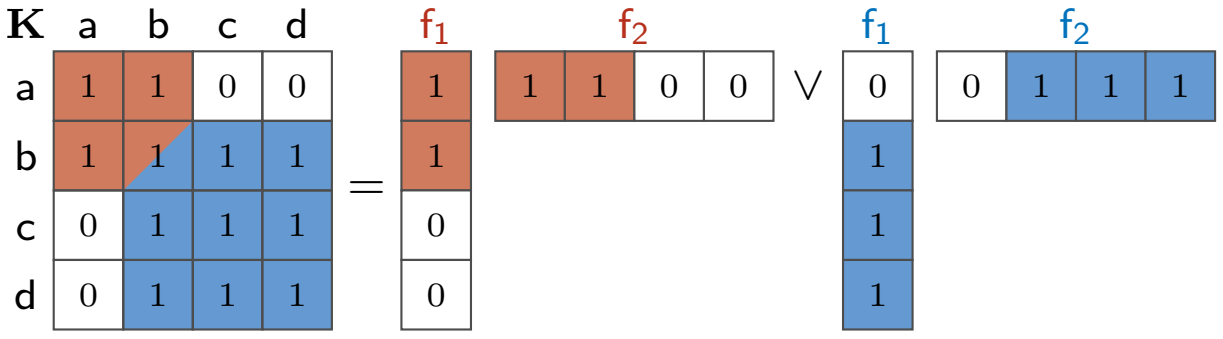
\begin{figure}[t]
    \centering
    \def\S{0.92}%
    \begin{tikzpicture}[scale=\S,
      x=0.5cm,y=0.5cm,
      cell/.style={draw=black!70,line width=0.4pt,minimum size=0.5cm,inner sep=0pt,transform shape},
      lbl/.style={font=\fontsize{8}{9}\selectfont,text height=1.6ex,text depth=0.4ex},
      plbl/.style={font=\fontsize{7}{8}\selectfont},
      op/.style={font=\fontsize{9}{10}\selectfont}]
    
    \fill[BrickRed!60]  (-0.5, 0.5) rectangle (1.5,-1.5);
    \fill[RoyalBlue!60] ( 0.5,-0.5) rectangle (3.5,-3.5);
    \fill[BrickRed!60] (0.5,-0.5) -- (1.5,-0.5) -- (0.5,-1.5) -- cycle;
    
    \foreach \r/\c/\v in {%
      0/0/1,0/1/1,0/2/0,0/3/0,%
      1/0/1,1/1/1,1/2/1,1/3/1,%
      2/0/0,2/1/1,2/2/1,2/3/1,%
      3/0/0,3/1/1,3/2/1,3/3/1}
      {\node[cell,plbl] at (\c,-\r) {$\v$};}
    \foreach \c/\t in {0/a,1/b,2/c,3/d} \node[lbl] at (\c,0.9) {$\mathsf{\t}$};
    \foreach \r/\t in {0/a,1/b,2/c,3/d} \node[lbl] at (-0.9,-\r) {$\mathsf{\t}$};
    \node[lbl] at (-0.9,0.9) {$\tensor$};
    
    \node[op] at (4.0,-1.5) {$=$};
    \def\g{0.35}
    \begin{scope}[shift={(5.0,0)}]
      \foreach \r/\v in {0/1,1/1} {\node[cell,fill=BrickRed!60,plbl] at (0,-\r) {$\v$};}
      \foreach \r/\v in {2/0,3/0} {\node[cell,fill=white,plbl]      at (0,-\r) {$\v$};}
      \foreach \c/\v in {1/1,2/1} {\node[cell,fill=BrickRed!60,plbl] at ({\c+\g},0) {$\v$};}
      \foreach \c/\v in {3/0,4/0} {\node[cell,fill=white,plbl]      at ({\c+\g},0) {$\v$};}
      \node[lbl,text=BrickRed] at (0,0.9)           {$\factorrel{1}$};
      \node[lbl,text=BrickRed] at ({2.5+\g},0.9)    {$\factorrel{2}$};
    \end{scope}
    \node[op] at ({10.0+\g},0) {$\lor$};
    \begin{scope}[shift={({11.0+\g},0)}]
      \node[cell,fill=white,plbl] at (0,0) {$0$};
      \foreach \r/\v in {1/1,2/1,3/1} {\node[cell,fill=RoyalBlue!60,plbl] at (0,-\r) {$\v$};}
      \node[cell,fill=white,plbl] at ({1+\g},0) {$0$};
      \foreach \c/\v in {2/1,3/1,4/1} {\node[cell,fill=RoyalBlue!60,plbl] at ({\c+\g},0) {$\v$};}
      \node[lbl,text=RoyalBlue] at (0,0.9)        {$\factorrel{1}$};
      \node[lbl,text=RoyalBlue] at ({2.5+\g},0.9) {$\factorrel{2}$};
    \end{scope}
    
    \node[anchor=south,align=center,font=\small] at (7,1.6) {
    $\mathsf{\color{BrickRed}{\factorrel{1}(a,1)}.\;
    \color{BrickRed}{\factorrel{1}(b,1)}.\;
    \color{RoyalBlue}{\factorrel{1}(b,2)}.\;
    \color{RoyalBlue}{\factorrel{1}(c,2)}.\;
    \color{RoyalBlue}{\factorrel{1}(d,2)}.}$ \\[2pt]
    $\mathsf{\color{BrickRed}{\factorrel{2}(a,1)}.\;
    \color{BrickRed}{\factorrel{2}(b,1)}.\;
    \color{RoyalBlue}{\factorrel{2}(b,2)}.\;
    \color{RoyalBlue}{\factorrel{2}(c,2)}.\;
    \color{RoyalBlue}{\factorrel{2}(d,2)}.}$ \\[2pt]
    $\mathsf{\pred(X,Y) \colonminus \factorrel{1}(X,I),\, \factorrel{2}(Y,I).}$};
    \end{tikzpicture}
    \caption{The rank-2 Boolean CP factorization of a relation $\pred$ and its corresponding tensor $\tensor$.}
    \label{fig:tiling}
\end{figure}
\end{example}

A common interpretation of a rank-$1$ relation is that of a \emph{tile} \citep{geerts2004tiling_dbs, miettinen2011btf}: a Cartesian product $d_{1} \times \dots \times d_{m}$ between $m$ subsets of the domain $d_n \subseteq \dom$, one for each mode $n \in \{1,\dots,m\}$. This shows up as an all-ones subtensor in the corresponding rank-$1$ tensor. A rank-$r$ Boolean CP factorization reconstructs a \emph{tiling}: the union of the $r$ tiles defined by its rank-$1$ component tensors. Therefore, it can represent exactly those relations made up of at most $r$ tiles.

\section{Low-Rank Probabilistic Datalog} \label{sec:loralog}

We are now ready to describe low-rank probabilistic Datalog (LoRaLog), a tractable fragment of probabilistic Datalog that models probabilistic relations with low-rank Boolean CP factorizations. Proofs can be found in the appendix. 

A LoRaLog program consists of two parts: a given Datalog program $(\facts, \rules)$ over the domain $\dom$ and a probabilistic Datalog program $(\facts_r, \rules_f, p_{\facts_r})$ over $\dom$ and $\ldom = \{\mathsf{1}, \dots, \mathsf{r}\}$ which factorizes the relations that make up $\facts$.

\begin{definition} \label{def:loralog}
    Given a recursion-free Datalog program ($\facts$, $\rules$) with $\facts$ all possible ground atoms and $\mathrm{Pred}(\facts)$ only in the body of $\rules$, a \emph{rank-$r$ LoRaLog program} is a tuple
    $\program_{r} = (\facts_r, \rules_f, p_{\facts_r}, \facts, \rules)$, with
    \begin{description}
        \item[\quad $\facts_r$] a set of  \emph{factorization facts},
        \[
        \begin{aligned}
            \facts_r = \{\factorrell{n}{\pred}(\cons,\mathsf{i}) \mid 
            & ~\pred/\mathsf{m} \in \mathrm{Pred}(\facts), \mathsf{n} \in \{\mathsf{1}, \dots, \mathsf{m}\}, \\ & ~\cons \in \dom, \mathsf{i} \in \ldom = \{\mathsf{1}, \dots, \mathsf{r}\}\};
        \end{aligned}
        \]
        \item[\quad $\rules_f$] a set of \emph{factorization rules},
        \[
            \begin{aligned}
                \rules_f = \bigl\{\,
                &\mathsf{\pred(X_1, \dots, X_m) \colonminus \factorrell{1}{\pred}(X_1, I), \dots, \factorrell{m}{\pred}(X_m, I).}\\
                & \mid \pred/\mathsf{m} \in \mathrm{Pred}(\facts) \,\bigr\} \text{,~and}
            \end{aligned}
        \]
        \item[\quad $p_{\facts_r}$] $: \facts_r \to [0,1]$ a function labeling facts in $\facts_r$.
    \end{description}
    The \emph{marginal probability} of a query atom $\queryatom$ is 
    \begin{equation*}
        \Prob_r(\queryatom) = \sum_{\world_r \subseteq \facts_r} \llbracket \world_r \cup \rules \cup \rules_f \models \queryatom \rrbracket \, \Prob(\world_r; p_{\facts_r}).
    \end{equation*}
\end{definition}
As each $\world_r$ induces exactly one $\world \subseteq \facts$ equal to $\model(\world_r \cup \rules_f) \cap \facts$, we will refer to $\world$ as an \textit{induced world}. We can rewrite a query atom's marginal probability in a LoRaLog program as a WMC over induced worlds. Here the probability of an induced world $\omega$ is no longer an independent product but a sum of the probabilities of the worlds $\omega_r$ that induce it.\begin{restatable}{eqblock}{prrdefinition}
\begin{align}
        &\Prob_r(\queryatom) = \sum_{\world \subseteq \facts} \llbracket \world \cup \rules \models \queryatom \rrbracket \Prob_r(\world) \text{~~with} \label{eq:prr_query}\\
        & \Prob_r(\world) = \sum_{\world_r \subseteq \facts_r} \llbracket\, \world = \model(\world_r \cup \rules_f) \cap \facts \,\rrbracket \Prob(\world_r) \label{eq:prr_world}
\end{align}
\end{restatable}
\begin{example}\label{ex:minimal}
Consider the rank-$1$ LoRaLog program in Figure \ref{fig:minimal_example} with a set of induced facts $\facts$ modeling the $\mathsf{(k)nows}$ relation between $(\mathsf{a})\mathsf{nn}$ and $(\mathsf{b})\mathsf{ob}$, and two rules defining $\mathsf{p2(a,b)}$ and $\mathsf{p3(a,b)}$ which are true if there is a length-two or length-three path between $\mathsf{ann}$ and $\mathsf{bob}$. The marginal probability $\Prob_1(\mathsf{p3(a,b)})$ is the WMC of the query formula 
\begin{align*}
\varphi_{\mathsf{p3(a,b)}} =
&~\mathsf{\factorrell{1}{k}(a,I_1), \factorrell{1}{k}(X,I_2), 
\factorrell{1}{k}(Y,I_3),}\\ &~\mathsf{\factorrell{2}{k}(X,I_1), \factorrell{2}{k}(Y,I_2),
\factorrell{2}{k}(b,I_3)},
\end{align*} which is the probability that there exist an $\mathsf{X}$ and $\mathsf{Y}$ such that $(\mathsf{a},\mathsf{X})$, $(\mathsf{X},\mathsf{Y})$ and $(\mathsf{Y},\mathsf{b})$ are each in a tile defined by a randomly sampled $\world_r$. Here every $\world_r$ defines only one tile, so $\mathsf{I_1},\mathsf{I_2}$ and $\mathsf{I_3}$ all ground to $\mathsf{1}$, which after minimization gives, 
\begin{align*} \varphi'_{\mathsf{p3(a,b)}} = &~\mathsf{\factorrell{1}{k}(a,1), \factorrell{1}{k}(X,1),\factorrell{2}{k}(X,1),
\factorrell{2}{k}(b,1)}.
\end{align*}
\end{example}

\begin{figure}[t]
    \centering
    \begin{tikzpicture}[x=0.82cm,y=0.82cm]
      \node[anchor=east,inner sep=0pt] at (0,-1) {%
        \begin{tikzpicture}[x=0.5cm,y=0.5cm]
          \draw (0,0) rectangle (2,-2);
          \draw (1,0) -- (1,-2);
          \draw (0,-1) -- (2,-1);
          \foreach \r/\c/\lab in {
            0/0/{}, 0/1/{},
            1/0/{}, 1/1/{}}
            \node[inner sep=1pt] at (\c+0.5,-\r-0.5) {\lab};
            \foreach \c/\t in {0/a,1/b} \node[anchor=base] at (\c+0.5,0.15) {$\mathsf{\t}$};
          \foreach \r/\t in {0/a,1/b} \node at (-0.3,-\r-0.5) {$\mathsf{\t}$};
          \node at (-0.3,0.3) {$\tensor$};
        \end{tikzpicture}%
      };
      \node[anchor=west,inner sep=0pt] at (0.2,-1) {$\begin{aligned}
          \facts_1 &= \{\mathsf{\factorrell{1}{k}(a,1)},\mathsf{\factorrell{1}{k}(b,1)},\mathsf{\factorrell{2}{k}(a,1)},\mathsf{\factorrell{2}{k}(b,1)}\}\\
          \rules_f &= \{\mathsf{k(X,Y) \colonminus \factorrell{1}{k}(X,I),\factorrell{2}{k}(Y,I).}\}\\
          \facts &= \{\mathsf{k(a,a)},\mathsf{k(a,b)},\mathsf{k(b,a)},\mathsf{k(b,b)}\}\\
          \rules &= \{\mathsf{p2(a,b) \colonminus k(a,X),k(X,b).,}\\
          ~&~~~~~~~\mathsf{p3(a,b) \colonminus k(a,X),k(X,Y),k(Y,b).}\}
      \end{aligned}$};
    \end{tikzpicture}
    \caption{A simple rank-$1$ LoRaLog program.}
    \label{fig:minimal_example}
\end{figure}

To show that query answering in a LoRaLog program is tractable, we first tighten the complexity bound of Theorem \ref{thm:tractor}, relying on the fact that any UCQ consisting only of unary relations is inversion-free. 
\begin{restatable}{theorem}{linearun} \label{thm:linearun}
    Suppose that $\varphi$ is a UCQ consisting only of unary relations. Then $\Prob(\varphi)$ can be computed with an OBDD of size $\mathcal{O}(\lvert \facts \rvert 2^{\lvert\varphi\rvert})$. 
\end{restatable}

Grounding the latent domain reduces the marginal probability of any query over a LoRaLog program to the WMC of a UCQ consisting only of unary relations, as illustrated for $\varphi_\mathsf{p3(a,b)}$. This WMC is computable with an OBDD that is linear in the domain size.

\begin{restatable}{theorem}{linearloralog} \label{thm:linear_loralog}
    Given a rank-$r$ LoRaLog program and a ground atom $\queryatom \in \base$, there exists an OBDD with size $\mathcal{O}(r\lvert \dom \rvert 2^{r^v\lvert\varphi_\queryatom\rvert})$ that computes $\Prob_r(\queryatom)$, where $v$ is the maximum number of distinct latent variables in a disjunct of the ranked DNF representation of $\varphi_\queryatom$.
\end{restatable}

The upper bound on the OBDD size remains exponential in $r^v$. Grounding over the latent variables, reranking and rewriting into DNF multiply the query size $\lvert\varphi_\queryatom\rvert$ by at most $r^v$. This remaining intractability in the rank restricts $r$ to small values in practice. 
TractOR only uses rank-$1$ factorizations, for instance.

\paragraph{Inference.} Since LoRaLog programs are a fragment of probabilistic Datalog, any standard inference approach can be used, but not all guarantee a linear-sized circuit. We follow these three steps. First, we derive the UCQ for $\queryatom$ using SLD-resolution \citep{kowalski1971sld} to partially evaluate \citep{lloyd1991partial_evaluation} the program down to (potentially non-ground) atoms over $\mathrm{Pred}(\facts_r)$. We further convert the UCQ to DNF and minimize it using standard techniques \citep{abiteboul1995foundations_dbs}. 

Second, we compile the minimized UCQ into an OBDD using the BDD package CUDD \citep{somenzi2015cudd} under the variable ordering of \citet{jha2011kcmeetsdb} to achieve the claimed tractability. Third, we compute the weighted model count on this OBDD in time linear in its size \citep{darwiche2002knowledge_compilation_map}, by assigning each inner node, which branches on a fact $\fact \in \facts_r$, the value $p_\fact \cdot high + (1-p_\fact) \cdot low$, where $high$ and $low$ are the values of its children along the edges where $\fact$ is true and false, respectively. The value of the root is the weighted model count.

\paragraph{Learning.} We can also learn the parameters of the program. Following \citet{kimmig2017amc}, the gradient with respect to each fact's probability can be efficiently read off the same OBDD, so we can learn the program's parameters by gradient descent. This matters because computing a factorization that reconstructs a given probabilistic relation is hard, as the deterministic case is already NP-hard \citep{miettinen2011btf}. We therefore always learn the parameters by gradient descent using the ground-truth induced facts as supervision.

\section{Expressivity of LoRaLog}
\begin{figure}
    \centering
        \tikzset{
      rex/.style={scale=0.5,x=0.6cm,y=0.6cm,
        cell/.style={draw=black,minimum size=0.6cm,inner sep=0pt,transform shape}}}
    \NewDocumentCommand{\rect}{O{black} O{1} m m}{%
      \begin{scope}[shift={#3}]%
        \foreach \r/\c/\v in {#4}{%
          \ifnum\v=0\relax
            \node[cell,fill=#1,fill opacity=#2] at (\c,-\r) {};%
          \else
            \node[cell,fill=black!4] at (\c,-\r) {};%
          \fi}%
      \end{scope}}
    
    \NewDocumentCommand{\minigrid}{O{black} O{100} mmmm}{%
      \begin{tikzpicture}[x=3.6pt,y=3.6pt,baseline=-1.8pt]
        \foreach \cc/\rr/\v in {0/0/#3, 1/0/#4, 0/1/#5, 1/1/#6}{%
          \ifnum\v=1 \def\fc{#1!#2!white}\else\def\fc{black!4}\fi
          \node[draw=black,line width=0.4pt,minimum size=3.6pt,inner sep=0pt,fill=\fc]
            at (\cc,-\rr) {};}%
      \end{tikzpicture}}
      
    \begin{tikzpicture}[rex,baseline=(current bounding box.center)]
      \rect[RoyalBlue][0.75]{(0,0)}      {0/0/1,0/1/1,1/0/1,1/1/1}
      \rect[RoyalBlue][0.75]{(2.5,0)}    {0/0/0,0/1/1,1/0/1,1/1/1}
      \rect[RoyalBlue][0.75]{(5,0)}      {0/0/1,0/1/0,1/0/1,1/1/1}
      \rect[RoyalBlue][0.75]{(7.5,0)}    {0/0/0,0/1/0,1/0/1,1/1/1}
      \rect[RoyalBlue][0.75]{(0,-2.5)}   {0/0/1,0/1/1,1/0/0,1/1/1}
      \rect[RoyalBlue][0.75]{(2.5,-2.5)} {0/0/0,0/1/1,1/0/0,1/1/1}
      \rect[BrickRed][0.75]{(5,-2.5)}   {0/0/1,0/1/0,1/0/0,1/1/1}
      \rect[BrickRed][0.75]{(7.5,-2.5)} {0/0/0,0/1/0,1/0/0,1/1/1}
      \rect[RoyalBlue][0.75]{(0,-5)}     {0/0/1,0/1/1,1/0/1,1/1/0}
      \rect[BrickRed][0.75]{(2.5,-5)}   {0/0/0,0/1/1,1/0/1,1/1/0}
      \rect[RoyalBlue][0.75]{(5,-5)}     {0/0/1,0/1/0,1/0/1,1/1/0}
      \rect[BrickRed][0.75]{(7.5,-5)}   {0/0/0,0/1/0,1/0/1,1/1/0}
      \rect[RoyalBlue][0.75]{(0,-7.5)}   {0/0/1,0/1/1,1/0/0,1/1/0}
      \rect[BrickRed][0.75]{(2.5,-7.5)} {0/0/0,0/1/1,1/0/0,1/1/0}
      \rect[BrickRed][0.75]{(5,-7.5)}   {0/0/1,0/1/0,1/0/0,1/1/0}
      \rect[RoyalBlue][0.75]{(7.5,-7.5)} {0/0/0,0/1/0,1/0/0,1/1/0}
    \end{tikzpicture}
    \hfill
    \begin{tikzpicture}[
      scale=0.92,baseline=(current bounding box.center),
      edge/.style={black!85,line width=.6pt,line join=round},
      hidden/.style={black!55,line width=.5pt,dash pattern=on 2pt off 1.5pt},
      redge/.style={BrickRed,line width=.7pt,line join=round},
      vlbl/.style={align=center,inner sep=0.8pt},
      axis/.style={ForestGreen,line width=.7pt,-{Stealth[length=4pt,width=3.5pt]}},
      alab/.style={ForestGreen,font=\small,inner sep=1.5pt},
    ]
    \coordinate (e)   at (0,0);   
    \coordinate (a)   at (2.4,-0.5);
    \coordinate (b)   at (0,2.2);
    \coordinate (c)   at (1.3,0.95);
    \coordinate (ab)  at (2.4,1.7);
    \coordinate (ac)  at (3.7,0.45);
    \coordinate (bc)  at (1.3,3.15);
    \coordinate (abc) at (3.7,2.65);
    \fill[black!5] (e) -- (a) -- (ac) -- (abc) -- (bc) -- (b) -- cycle;
    \def\curveCB{.. controls (0.66,1.16) and (0.23,1.57) ..}  
    \def\curveBA{.. controls (1.27,2.06) and (2.50,2.21) ..} 
    \def\curveAC{.. controls (3.07,1.84) and (2.27,1.28) ..}  
    \fill[BrickRed!18]
      (c) \curveCB (b) -- (bc) -- (abc) \curveAC (c) -- cycle;
    \draw[hidden] (e) -- (c) -- (ac);
    \draw[hidden] (c) -- (bc);
    \draw[redge] (c) \curveCB (b) -- (bc) -- (abc) \curveAC (c) -- cycle;
    \draw[redge] (b) \curveBA (abc);
    \draw[axis] (a) -- ($(e)!1.22!(a)$) node[alab,right=0pt] {$\mathsf{k(a,a)}$};
    \draw[axis] (b) -- ($(e)!1.25!(b)$) node[alab,above] {$\mathsf{k(a,b)}$};
    \draw[axis] (e) -- ($(e)!1.42!(c)$);
    \path (e) -- (c) node[alab,pos=0.5,sloped,anchor=north,yshift=-1pt] {$\mathsf{k(b,a)}$};
    \draw[edge] (b) -- (e) -- (a) -- (ac) -- (abc) -- (ab) -- cycle;
    \draw[edge] (a) -- (ab);
    \newcommand{\vpair}[4]{\minigrid[#1][75]#3\\[1pt]\minigrid[#2][75]#4}
    \node[vlbl,below left]          at (e)   {\vpair{RoyalBlue}{RoyalBlue}{{0}{0}{0}{0}}{{0}{0}{0}{1}}};
    \node[vlbl,below=1pt]           at (a)   {\vpair{RoyalBlue}{BrickRed}{{1}{0}{0}{0}}{{1}{0}{0}{1}}};
    \node[vlbl,left=1pt]            at (b)   {\vpair{RoyalBlue}{RoyalBlue}{{0}{1}{0}{0}}{{0}{1}{0}{1}}};
    \node[vlbl,below right=1pt]     at (c)   {\vpair{RoyalBlue}{RoyalBlue}{{0}{0}{1}{0}}{{0}{0}{1}{1}}};
    \node[vlbl,right=1pt]      at (ab)  {\vpair{RoyalBlue}{BrickRed}{{1}{1}{0}{0}}{{1}{1}{0}{1}}};
    \node[vlbl,right=1pt]           at (ac)  {\vpair{RoyalBlue}{BrickRed}{{1}{0}{1}{0}}{{1}{0}{1}{1}}};
    \node[vlbl,above=1pt]           at (bc)  {\vpair{BrickRed}{BrickRed}{{0}{1}{1}{0}}{{0}{1}{1}{1}}};
    \node[vlbl,right=1pt]           at (abc) {\vpair{BrickRed}{RoyalBlue}{{1}{1}{1}{0}}{{1}{1}{1}{1}}};
    \foreach \v in {e,a,b,c,ab,ac,bc,abc} \fill (\v) circle (0.9pt);
    \end{tikzpicture}
    
    \caption{(Left) All possible $\mathsf{(k)nows}$ relations from Example \ref{ex:minimal}, with rank-$2$ relations colored red. (Right) Illustration of the hypercube spanned by the marginal probabilities of $\mathsf{k(a,a)}$, $\mathsf{k(a,b)}$ and $\mathsf{k(b,a)}$ expressible by a rank-$1$ LoRaLog program. The corner with $\Prob_1(\mathsf{k(a,b)}) = \Prob_1(\mathsf{k(b,a)}) = 1$ and $\Prob_1(\mathsf{k(a,a)}) = 0$ is inexpressible as it requires all probability mass to be on rank-$2$ worlds.}
    \label{fig:worlds_and_polytope}
\end{figure}
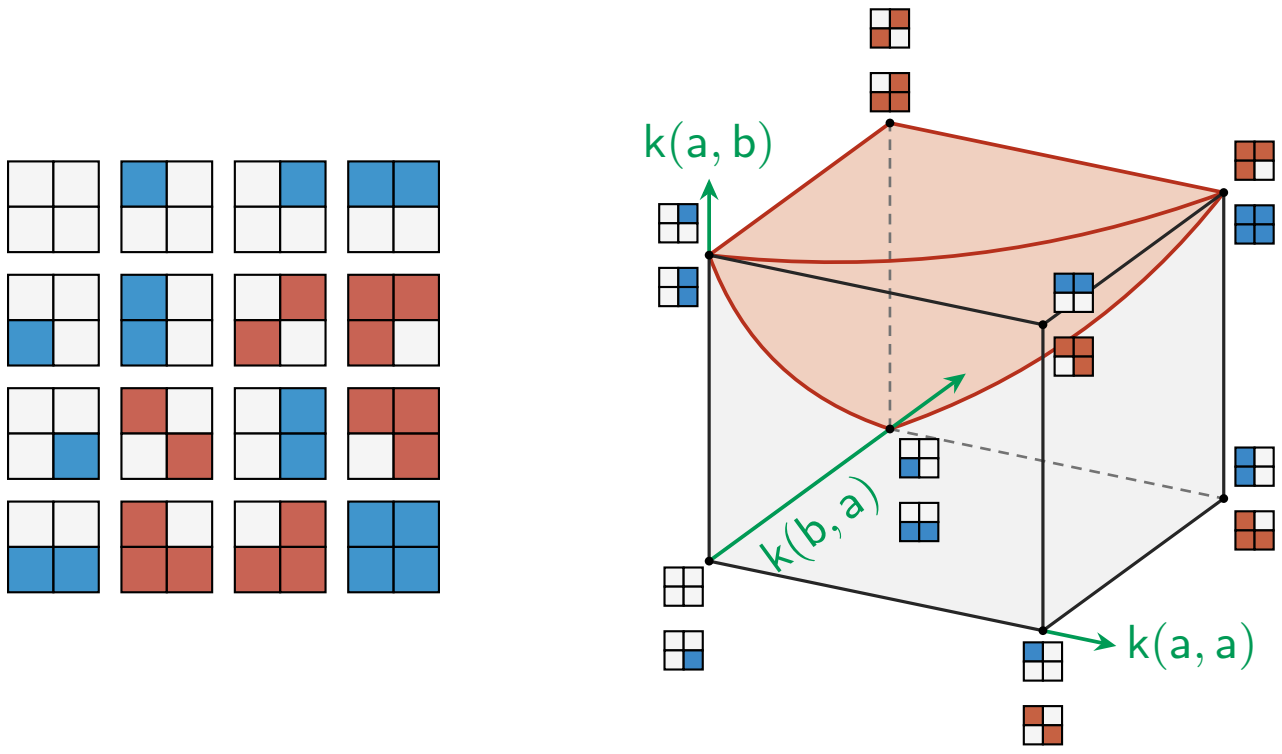

The tractability of LoRaLog programs inevitably comes at a cost in terms of expressivity.
The factorization given by $\facts_r$ and $\rules_f$ can only reconstruct induced worlds $\world \subseteq \facts$ whose relations have rank at most $r$, that is, relations made up of at most $r$ tiles. We write $\mathrm{rank}_r(\facts)$ for this set of induced worlds of rank at most $r$. Every induced world from Example~\ref{ex:minimal} consists of at most two tiles, see Figure~\ref{fig:worlds_and_polytope} (left), so a rank-$2$ factorization can reconstruct all of them. At rank $1$, however, no possible world $\world_r$ reconstructs a rank-$2$ induced world, so these worlds receive no probability mass ($\Prob_r(\world) = 0$ in Equation \ref{eq:prr_world}). 

The absence of high-rank induced worlds causes two expressivity limitations. The first is a \textit{collapse of equivalence classes}: queries entailed by exactly the same low-rank induced worlds receive the same probability as if they were logically equivalent.

\begin{restatable}[Collapse of equivalence classes]{theorem}{equivalence}\label{thm:equivalence}
Let $(\facts_r, \rules_f, p_{\facts_r}, \facts, \rules)$ be a rank-$r$ LoRaLog program and let $\queryatom$ and $\mathsf{s}$ be two query atoms. Write $\mathrm{Mod}(\queryatom) = \{ \world \mid \world \cup \rules \models \queryatom \}$ for the set of induced worlds $\world \subseteq \facts$ that entail $\queryatom$ and likewise for $\mathsf{s}$. 
Then if $\mathrm{Mod}(\queryatom) \cap \mathrm{rank}_r(\facts) = \mathrm{Mod}(\mathsf{s}) \cap \mathrm{rank}_r(\facts)$, it holds that $\Prob_r(\queryatom) = \Prob_r(\mathsf{s})$.
\end{restatable}

In Example \ref{ex:minimal}, the query with formula $\mathsf{k(a,b)}, \mathsf{k(b,a)}$ is entailed in only one rank-$1$ induced world, the one in which all induced facts are true. It therefore gets the same probability as $\mathsf{k(a,a)}, \mathsf{k(a,b)}, \mathsf{k(b,a)}, \mathsf{k(b,b)}$. For the same reason, one can check that $\varphi_{\mathsf{p3(a,b)}}$ is equivalent to $\varphi_{\mathsf{p2(a,b)}}$ over the rank-$1$ LoRaLog program from Example \ref{ex:minimal}.

The second limitation is that not all combinations of marginals over query formulas remain expressible at the same time. We term this the \emph{shrinking of the marginal polytope}: even when queries are entailed by different low-rank induced worlds, some combinations of marginals remain out of reach, as they would require probability mass on a high-rank world. The \textit{marginal polytope} \citep{wainwright2008graphical} refers to the set of all jointly expressible marginal probabilities.

It suffices to look only at the marginals of the ground atoms in $\facts$. Suppose we want to express $\Prob_1(\mathsf{k(a,b)}) = \Prob_1(\mathsf{k(b,a)}) = 1$ and $\Prob_1(\mathsf{k(a,a)}) = \Prob_1(\mathsf{k(b,b)}) = 0$. As these marginals are deterministic, all probability mass must sit on the single world $\{\mathsf{k(a,b)}, \mathsf{k(b,a)}\}$, which requires a rank-$2$ factorization to reconstruct. Fixing an order on $\facts$, every set of marginals is a vector with, e.g., $\Prob_1(\mathsf{k(a,a)})$ as the first element, $\Prob_1(\mathsf{k(a,b)})$ as the second, etc. In an ordinary probabilistic Datalog program, these vectors fill the unit hypercube: every combination is expressible, and each corner is a deterministic distribution putting all mass on one world. In a LoRaLog program, the corners belonging to high-rank worlds drop out, as visualized in Figure \ref{fig:worlds_and_polytope} (right).

\begin{restatable}[Shrinking of the marginal polytope]{theorem}{marginalpolytope}\label{thm:marginal_polytope}
    Let $\program_r = (\facts_r, \rules_f, p_{\facts_r}, \facts, \rules)$ be a rank-$r$ LoRaLog program. If some induced world $\world \subseteq \facts$ is not in $\mathrm{rank}_r(\facts)$, then there exists a combination of marginal probabilities over atoms in $\facts$ that is not expressible by $\program_r$.
\end{restatable}

We have shown this limitation only for the marginal polytope of facts in $\facts$, but similar reasoning applies to any UCQ over $\facts$. Fortunately, a LoRaLog program with sufficient rank can express any distribution over induced worlds that the product distribution of a regular probabilistic Datalog program can express. With one tile per tuple ($r = \lvert \facts \rvert$), we can simulate an independent parameter per induced fact in $\facts$. 

\section{Ensembles of LoRaLog Programs}

The previous section showed that a single LoRaLog program has limited expressivity, due to the omission of high-rank induced worlds. So in this section, we increase the expressivity while maintaining tractability using \emph{ensembles}, generalizing TractOR.

\begin{definition} \label{def:ensemble}
    An \emph{ensemble of LoRaLog programs} is a tuple $\program^k_{r,Agg} = (S,Agg)$ with $Agg : [0,1]^k \to [0,1]$ an aggregator function and $S$ a set $\{\program^{(1)}_r, \dots, 
    \program^{(k)}_r\}$ of $k$ rank-$r$ LoRaLog programs with identical rules $\rules$ and induced facts $\facts$. The marginal probability of a query atom $\queryatom$ over this ensemble is
    \begin{equation*}
        \Prob^{k}_{r,Agg}(\queryatom) = Agg(\Prob^{(1)}_r(\queryatom), 
        \dots, \Prob^{(k)}_r(\queryatom)),
    \end{equation*}
    with $\Prob^{(j)}_r$ the marginal of the $j$th LoRaLog program. 
\end{definition}

The special case of averaging the ensemble's predictions (i.e., $Agg = \mathrm{avg}(x_1,\dots,x_k)=\frac{1}{k}\sum^k_{j=1} x_j$) was proposed by \citet{friedman2020tractor} as TractOR\footnote{However, TractOR is stated only for binary predicates, works directly on UCQs and ties the factorization predicates ($\factorrell{1}{\pred} = \factorrell{2}{\pred}$), therefore representing only symmetric relations.}.
However, the average aggregator is not able to prevent the shrinking of the marginal polytope for low ranks, as it must strictly underestimate some marginal probabilities for atoms in $\facts$, as will be shown later in Theorem \ref{thm:ineq_nor_avg}.

\begin{restatable}{theorem}{polytopeavg}\label{thm:polytope_avg}
Let $\program^k_{r,\mathrm{avg}} = (S, \mathrm{avg})$ be an ensemble of $k$ rank-$r$ LoRaLog programs with the average aggregator. If some induced world $\world \subseteq \facts$ is not in $\mathrm{rank}_r(\facts)$, then there exists a combination of marginal probabilities over atoms in $\facts$ that is not expressible by $\program^k_{r,\mathrm{avg}}$.
\end{restatable} 

As opposed to taking the average, we argue for the noisy-or $\mathrm{n\text{-}or}(x_1,\dots,x_k) = 1 -\prod^k_{j=1} (1-x_j)$ as it does recover the marginal polytope over atoms in $\facts$. The average ensemble can be seen as a mixture with uniform weights, while the noisy-or gives the probability that at least one program in the ensemble independently proves the query atom \citep[Sec.~5.4.1]{koller2009pgms}. We show the improved expressivity of the noisy-or by comparing the expressivity of a noisy-or ensemble
of LoRaLog programs $\program^{k}_{r,\mathrm{n\text{-}or}} = (S, \mathrm{n\text{-}or})$ with the program $\program_{rk}$ where the $k$ programs in $S$ are \textit{pooled}. In this pooled program, the sets of probabilistic facts, rules, and probability functions are combined. The pooled program is the same regardless of the aggregator.

\begin{definition}
    The \emph{pooled program} of an ensemble of $k$ rank-$r$ programs $(S,Agg)$ is a rank-$rk$ program with $\rules_f$ the shared factorization rules,  $\facts_{rk} = \cup^k_{j=1} \facts^{(j)}_r$, and $p_{\facts_{rk}}(\fact) = p_{\facts^{(j)}_{r}}(\fact)$ if $\fact \in \facts^{(j)}_{r}$, after renaming latent constants.
\end{definition}

With the noisy-or aggregator, the marginal probability of a query atom in $\facts$ over an ensemble of $k$ rank-$r$ programs is equal to the marginal probability of its pooled program, recovering the corners of the marginal polytope up to rank $rk$, with full recovery for large enough $k$.

\begin{restatable}{theorem}{equalnor}\label{thm:equal_nor}
Let $\program^k_{r,\mathrm{n\text{-}or}} = (S, \mathrm{n\text{-}or})$ be an ensemble of $k$ rank-$r$ LoRaLog programs with a noisy-or aggregator and $\program_{rk}$ its pooled program. For any query atom $\queryatom \in \facts$ it holds that  $\Prob_{r,\mathrm{n\text{-}or}}^{k}(\queryatom) = \Prob_{rk}(\queryatom)$.
\end{restatable}

As the overhead of inference in an ensemble of rank-$r$ programs is linear in $k$ compared to a single rank-$r$ program, this implies that noisy-or ensembles can jointly express marginals over atoms in $\facts$ requiring probability mass on rank-$rk$ induced worlds $\world\subseteq\facts$, despite being tractable in $k$. For general query atoms $\queryatom \in \base$, we have that ensembles with either aggregator are a lower bound for the marginal probability computed by their (shared) pooled program, where the noisy-or gives a tighter bound given the same set of programs.

\begin{restatable}{theorem}{ineqnoravg}\label{thm:ineq_nor_avg}
    Let $S$ be a set of $k$ rank-$r$ LoRaLog programs, and let $\program^{k}_{r,\mathrm{n\text{-}or}} = (S,\mathrm{n\text{-}or})$ and $\program^{k}_{r,\mathrm{avg}} = (S,\mathrm{avg})$ be the ensembles over $S$ with the noisy-or and average aggregator, respectively. Write $\Prob_{rk}$ for the marginal probability computed by their pooled program and let $\queryatom \in \base$ be a ground query. Then it holds that $\Prob_{rk}(\queryatom) \geq \Prob^k_{r,\mathrm{n\text{-}or}}(\queryatom) \geq \Prob^k_{r,\mathrm{avg}}(\queryatom)$.
\end{restatable}

The difference between the probability of the noisy-or ensemble and its pooled program is equal to the probability assigned to the worlds $\world_{rk} \subseteq \facts_{rk}$ with $\world_{rk} = \cup_j \world^{(j)}_{r}$ such that $\world_{rk} \cup \rules \cup \rules_f$ entails $\queryatom$ while there exists no single world $\world_r^{(j)}$ for which $\world_r^{(j)} \cup \rules \cup \rules_f$ entails $\queryatom$. The ensemble is therefore incomplete: it misses
exactly those proofs of $\queryatom$ that combine facts from different programs in the ensemble. For the query atoms in $\facts$, no such proofs are missed, which explains Theorem \ref{thm:equal_nor}. We only have $\Prob^k_{r,\mathrm{n\text{-}or}}(\queryatom) = \Prob^k_{r,\mathrm{avg}}(\queryatom)$ in some degenerate cases, which explains Theorem \ref{thm:polytope_avg}.

\section{Related Work}
While lifted inference \citep{vandenbroeck2021lifted_book} has focused on identifying tractable query classes, rewriting intractable queries into a tractable form remains comparatively underexplored. One closely related work, apart from TractOR \citep{friedman2020tractor}, is 
\citet{vandenbroeck2013approxbinaryevidence}, which approximates binary evidence with a bounded-rank Boolean matrix factorization to keep inference polynomial in the size of the evidence. Unlike our work, it focuses on factorizing evidence and on the symmetric lifted inference setting, where weights are attached to predicates rather than to individual facts. 

Boolean tensor factorizations have also been used for predicate invention \citep{kemp2006irm, kok2007statistical_predicate_invention,bouchard2015approximate}, to learn probabilistic clusterings of domain elements and new relations over these clusters. We learn similar clusters, but with a different aim: compressing relations to make inference tractable.

Real-valued factorizations underlie a prominent family of knowledge graph embeddings \citep{nickel2011rescal, yang2015distmult, trouillon2016complex, kazemi2018simple, chen2019ukge, balazevic2019tucker}, but these aim at predicting missing facts rather than approximating relations faithfully. \citet{loconte2023generativemodels} recast this embedding family as probabilistic circuits, allowing logical constraints, but only over simple facts. Neural graph reasoning  \citep{ren2024neuralgraphreasoning} does focus on complex queries but often either lacks clear, interpretable logical semantics (e.g., due to learnable operators) or focuses on fuzzy logic, which is often unsuited for probabilistic inference and learning \citep{vankrieken2022fuzzy}.

\begin{table}[t]
    \centering
    \small
    \setlength{\tabcolsep}{4pt}
    \begin{tabular}{@{}lrrrrr@{}}
    \toprule
              & \multicolumn{1}{c}{\#\,Const.} & \multicolumn{1}{c}{\#\,Pred.} & \multicolumn{1}{c}{\#\,Facts} & \multicolumn{1}{c}{Avg.} & \multicolumn{1}{c}{Std.} \\
    \midrule
    Countries & 272    & 2  & 1,139   & 1.000 & 0.000 \\
    PPI5k     & 4,999  & 7  & 271,666 & 0.415 & 0.213 \\
    CN15k     & 15,000 & 36 & 241,158 & 0.629 & 0.232 \\
    \bottomrule
    \end{tabular}
    \caption{Statistics of the knowledge graphs used in this paper. The columns show the number of constants, predicates and labeled facts, and the average (Avg.\@) and standard deviation (Std.\@) of the labeled facts' probabilities. Rows for PPI5k and CN15k are adapted from \citet{chen2019ukge}.}
    \label{tab:dataset_stats}
\end{table}

\begin{table}[t]
  \centering
  \small
  \setlength{\tabcolsep}{5pt}
  \begin{tabular}{@{}lcccc@{}}
    \toprule
              & Example     & Countries      & PPI5k        & CN15k \\
    \midrule
    LR        & $1$         & $0.1$          & $0.05$ & $0.05$ \\
    BS        & 32          & 64             & 512 & 512 \\
    Steps     & 2000        & 2500           & 10000 & 10000 \\
    $k$       & $\{1,2,3\}$ & $\{20,40,80\}$ & \multicolumn{2}{r}{$\{200,400,800\}$} \\
    $r$       & $\{1,2,3\}$ & $\{1,2,3\}$    & $1$ & $1$ \\
    Loss      & BCE         & BCE            & bal.\ BCE    & BCE \\
    $\lambda$ & --          & $0.1$          & $0.1$        & -- \\
    \bottomrule
  \end{tabular}
  \caption{Hyperparameters for the learning experiments: learning rate (LR), batch size (BS), training steps, number of ensemble components $k$, rank of each component at test time $r$, loss (bal.\ = balanced) and regularization weight $\lambda$.}
  \label{tab:hyperparams}
\end{table}

\section{Experiments}
In this section, we validate our theoretical claims with two sets of experiments. First, we compare the size of the OBDDs constructed for inference in LoRaLog programs to those for probabilistic Datalog. Second, we train ensembles of LoRaLog programs on various uncertain knowledge graphs shown in Table \ref{tab:dataset_stats} and compare the quality of the marginals on simple queries ($\queryatom \in \facts$) and complex queries ($\queryatom \in \base \!\setminus\! \facts$). We repeat all experiments on 10 seeds and report the mean, except for the OBDD size experiment, which is deterministic. Hyperparameters are shown in Table \ref{tab:hyperparams}. Full experimental details are provided in the appendix. 
For both experiments, we focus on six types of query atoms defined in Table \ref{tab:query_defs}.

\begin{table}
\centering
\small
\begin{tabular}{@{}l@{\;}c@{\;}l@{}}
\toprule
\multicolumn{3}{@{}l}{\textit{Safe}} \\
\addlinespace[2pt]
$\mathsf{symm(X,Y)}$          & $\colonminus$ & $\mathsf{r(X,Y).}$ \\
                                  & $\colonminus$ & $\mathsf{r(Y,X).}$ \\
\addlinespace[2pt]
$\mathsf{inter(X,Y,Z)}$     & $\colonminus$ & $\mathsf{r(X,Z), s(Y,Z).}$ \\
\addlinespace[2pt]
$\mathsf{union(X,Y,Z)}$     & $\colonminus$ & $\mathsf{r(X,Z).}$ \\
                                  & $\colonminus$ & $\mathsf{s(Y,Z).}$ \\
\addlinespace[2pt]
$\mathsf{path2(X,Y)}$       & $\colonminus$ & $\mathsf{r(X,Z), s(Z,Y).}$ \\
\midrule
\multicolumn{3}{@{}l}{\textit{\#P-hard}} \\
\addlinespace[2pt]
$\mathsf{path3(X,Y)}$     & $\colonminus$ & $\mathsf{r(X,Z1), s(Z1,Z2), t(Z2,Y).}$ \\
\addlinespace[2pt]
$\mathsf{inv(Z)}$         & $\colonminus$ & $\mathsf{s(X,Y), r(X,Z).}$ \\
                                  & $\colonminus$ & $\mathsf{s(X,Y), t(Y,Z).}$ \\
\bottomrule
\end{tabular}
\caption{Definition of the six query types, where $\mathsf{r}$, $\mathsf{s}$ and $\mathsf{t}$ are replaced with concrete predicates in the experiments.}
\label{tab:query_defs}
\end{table}

The queries $\mathsf{inter},\mathsf{union}, \mathsf{path2}$ and $\mathsf{path3}$ correspond to the standard queries $\mathsf{2i}, \mathsf{2u}, \mathsf{2p}$ and $\mathsf{3p}$ introduced by \citet{hongyu2020query2box} for complex logical query answering.

\begin{figure}
    \centering\includegraphics[width=\linewidth]{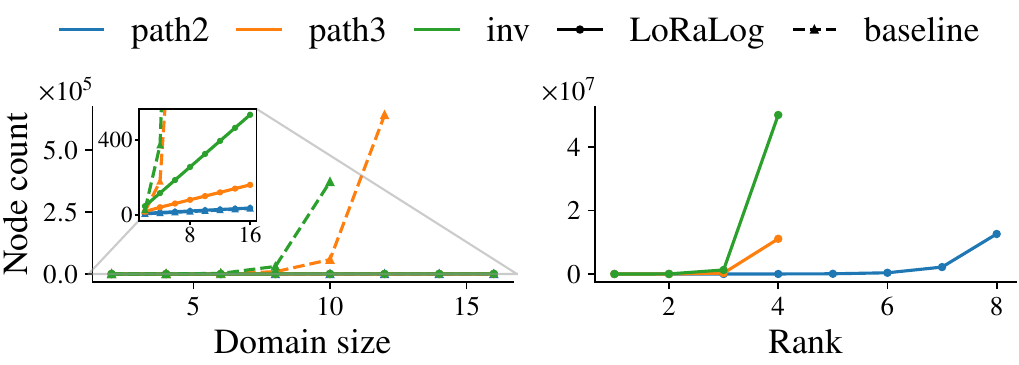}
    \caption{OBDD node count for probabilistic Datalog (baseline) and LoRaLog programs with (left) fixed rank $1$ but growing domain size and (right) growing rank on a fixed domain of size 10. In accordance with Theorem \ref{thm:linear_loralog}, LoRaLog's OBDDs are linear in the domain size but potentially exponential in the rank.}
    \label{fig:synthetic}
\end{figure}

\paragraph{OBDD size.} For the first experiment, we build three synthetic probabilistic relations $\mathsf{r}, \mathsf{s}$ and $\mathsf{t}$ over the same domain. As a baseline, we compile the query formula over these relations into an OBDD using CUDD \citep{somenzi2015cudd}, mimicking inference in probabilistic Datalog. We do the same for LoRaLog programs with increasing rank following our inference approach. We stop after one hour or when CUDD runs out of memory. The results for queries $\mathsf{path2}$, $\mathsf{path3}$ and $\mathsf{inv}$ are shown in Figure \ref{fig:synthetic}. The other queries contain no logical variables, so they do not depend on the domain size.

The baseline's OBDDs grow linearly in the domain size on the safe $\mathsf{path2}$ query but much faster for $\#P$-hard queries even on small domains. For LoRaLog programs, they grow linearly in the domain size for all queries but much faster in the rank, in accordance with Theorem \ref{thm:linear_loralog}. Rank-$1$ LoRaLog programs were able to scale to a domain of $\sim$1 million constants before hitting the limit, showing LoRaLog is indeed tractable for large low-rank probabilistic relations. 
\begin{figure}
    \centering
\includegraphics[width=\linewidth]{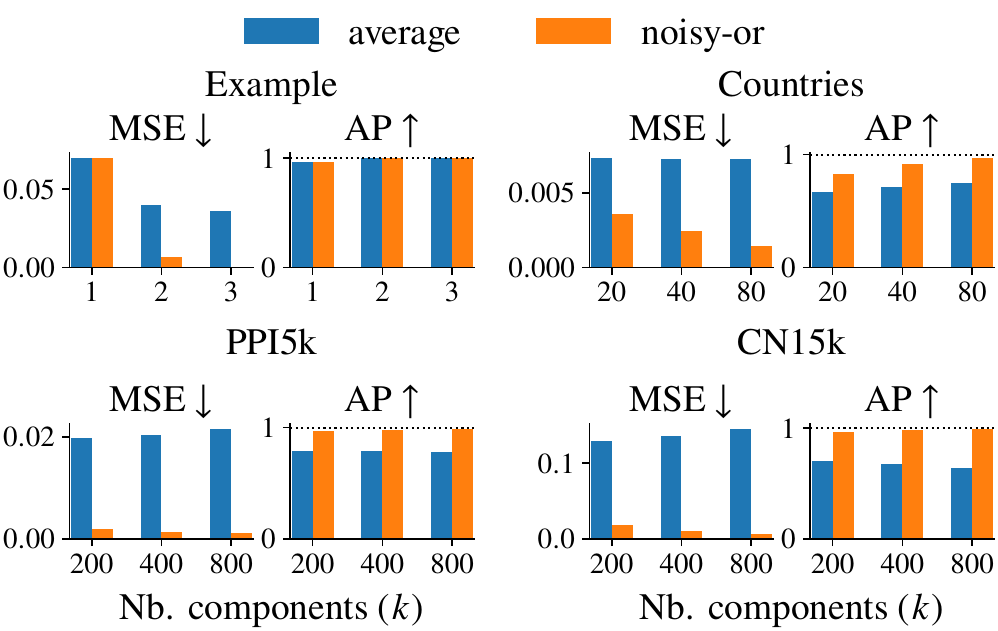}
    \caption{Quality of marginals computed for simple links ($\queryatom \in \facts$) by noisy-or and average ensembles of rank-$1$ LoRaLog programs for increasing nb. components $k$. Following Theorems \ref{thm:polytope_avg} and \ref{thm:equal_nor}, noisy-or outperforms average on both MSE and AP, approaching zero MSE for increasing $k$. Relative standard errors stay below 1.5\% (MSE) and 0.8\% (AP).
    }
    \label{fig:simple}
\end{figure}

\begin{table*}
    \centering
    \small
    \begin{tabular}{ll cccc cccccc}
    \toprule
    \multicolumn{2}{l}{Countries} & \multicolumn{4}{c}{MSE} & \multicolumn{6}{c}{AP} \\
    \cmidrule(lr){3-6} \cmidrule(lr){7-12}
    Rank & Aggregator & symm & inter & union & path2 & symm & inter & union & path2 & path3 & inv \\
    \midrule
    \multirow{2}{*}{r=1} & average & 0.340 & 0.378 & 0.348 & 0.437 & 0.992 & 0.988 & 0.991 & 0.956 & 0.942 & 0.983 \\
     & noisy-or & 0.013 & 0.122 & 0.036 & 0.426 & 1.000 & 0.997 & 0.999 & 0.884 & 0.791 & 0.967 \\
     \cmidrule(lr){1-12}
    \multirow{2}{*}{r=2} & average & 0.237 & 0.288 & 0.252 & 0.366 & 0.992 & 0.989 & 0.991 & 0.955 & 0.943 & 0.976 \\
     & noisy-or & 0.013 & 0.121 & 0.036 & 0.411 & 1.000 & 0.997 & 0.999 & 0.877 & 0.829 & 0.974 \\
     \cmidrule(lr){1-12}
    \multirow{2}{*}{r=3} & average & 0.173 & 0.224 & 0.191 & 0.305 & 0.991 & 0.989 & 0.991 & 0.951 & -- & -- \\
     & noisy-or & 0.013 & 0.118 & 0.036 & 0.395 & 1.000 & 0.997 & 0.999 & 0.876 & -- & -- \\
    \bottomrule
    \end{tabular}
    \addtocounter{table}{1}
    \caption{Quality of the marginals computed for complex queries by ensembles with 80 components trained on the Countries knowledge graph evaluated by distributing components across programs of increasing rank. Relative standard errors stay below 3.7\% (MSE) and 0.7\% (AP). The symbol $-$ indicates the evaluation exceeded our computational budget.}
    \label{tab:rank_countries}
\end{table*}

\paragraph{Expressivity.} For the second experiment, we work with the running example (Figure \ref{fig:knows_likes}) and three well-known (probabilistic) knowledge graphs. First, we use the Countries knowledge graph introduced by \citet{bouchard2015approximate}, with two Boolean relations $\mathsf{locatedIn}$ and $\mathsf{neighborOf}$ over 272 regions of the world. We treat true and false facts as labeled with probability one and zero, respectively. Second, we use two uncertain knowledge graphs PPI5k, a protein-protein interaction network over 4,999 constants, and CN15k, a subset of ConceptNet \citep{speer2017concept} over 15,000 constants, both introduced by \citet{chen2019ukge}. 

As we are interested in expressivity, we train on the full graph, but only on simple facts. We test the quality of the computed marginals on simple queries ($\queryatom \in \facts$) and complex queries ($\queryatom \in \base \setminus \facts$) using the Mean Squared Error (MSE) and Average Precision (AP). Following the closed-world assumption of PLP, unlabeled facts get probability zero. Because of the many unlabeled facts in PPI5k and CN15k, we sample $128$ of them for every labeled fact at every step. 

\begin{table}
\centering
\small
{
\begin{tabular}{ll cccc}
\toprule
  &   & \multicolumn{4}{c}{MSE} \\
\cmidrule(lr){3-6}
Aggregator & Dataset & symm & inter & union & path2 \\
\midrule
\multirow{4}{*}{average} & Example & 0.058 & 0.043 & 0.037 & 0.123 \\
 & Countries & 0.340 & 0.378 & 0.348 & 0.437 \\
 & PPI5k & 0.041 & 0.005 & 0.022 & 0.070 \\
 & CN15k & 0.196 & 0.145 & 0.203 & 0.126 \\
 \cmidrule(lr){1-6}
\multirow{4}{*}{noisy-or} & Example & 0.000 & 0.091 & 0.001 & 0.239 \\
 & Countries & 0.013 & 0.122 & 0.036 & 0.426 \\
 & PPI5k & 0.004 & 0.023 & 0.005 & 0.140 \\
 & CN15k & 0.008 & 0.134 & 0.007 & 0.137 \\
\bottomrule
\end{tabular}
}
\addtocounter{table}{-2}
\caption{Quality of the marginals computed by noisy-or and average ensembles of rank-$1$ LoRaLog programs for complex queries. The difference between the true marginals and those the noisy-or ensembles compute correlates with high-rank query types, in accordance with Theorem \ref{thm:ineq_nor_avg}. Relative standard errors stay below 9.9\%.}
\label{tab:comp}
\end{table}

Figure \ref{fig:simple} shows the quality of simple query marginals of rank-$1$ ensembles for increasing $k$. For Example and Countries, we evaluate on all facts. For PPI5k and CN15k, we evaluate on all labeled facts and an equal number of sampled negative facts, fixed across seeds. With more components, the MSE of the noisy-or ensembles approaches zero, but that of the average ensembles does not, in line with Theorems \ref{thm:polytope_avg} and \ref{thm:equal_nor}. This inexpressivity also affects the separation of likely and unlikely facts indicated by the difference in AP. 

Table~\ref{tab:comp} reports MSE on 2000 complex queries of each safe type for the largest ensembles from Figure~\ref{fig:simple}. For the $\#P$-hard queries, we cannot compute ground-truth probabilities, but we report AP on binarized labels in the appendix. 

Following Theorem \ref{thm:ineq_nor_avg}, the error consists of two parts: the factorizations' approximation error on simple facts and the underestimation of the ensembles. For our rank-$1$ programs, no underestimation is expected for $\mathsf{symm}$ and $\mathsf{union}$, in contrast to $\mathsf{inter}$ and $\mathsf{path2}$ queries, which may need facts from different tiles to be true. This explains why the noisy-or has high MSE on $\mathsf{inter}$ and $\mathsf{path2}$, relative to $\mathsf{symm}$ and $\mathsf{union}$.

The average sometimes attains a lower MSE than the noisy-or, seemingly contradicting Theorem \ref{thm:ineq_nor_avg}. However, Theorem \ref{thm:ineq_nor_avg} assumes identical parameters, while here \textit{the average ensembles learn different parameters}, which can reduce underestimation (lower MSE for $\mathsf{inter}$ and $\mathsf{path2}$) despite high approximation error (higher MSE for $\mathsf{symm}$ and $\mathsf{union}$). 

Finally, we take the ensembles of 80 rank-1 programs trained on the Countries knowledge graph for Figure \ref{fig:simple} and evaluate them as ensembles of 40 rank-2 and 27 rank-3 programs, adding one all-zeros program in the rank-3 case (Table \ref{tab:rank_countries}). Since the parameters stay fixed, this illustrates that increasing the rank improves the quality of the marginals on complex queries by decreasing underestimation.

\section{Conclusion and Future Work}\label{sec:conclusion}
LoRaLog is a low-rank fragment of probabilistic Datalog where inference for any query, even $\#P$-hard ones, needs a circuit only linear in the domain size. This comes at a cost: the bound stays exponential in the rank, inequivalent queries can collapse, and the marginal polytope shrinks. Noisy-or ensembles improve the first and last limitations: they match their pooled program on simple queries and lower bound it on complex ones. We are able to build circuits for $\#P$-hard queries with large domains up to $\sim$1 million constants, although only for low ranks. Noisy-or ensembles reconstruct simple links almost perfectly, and pooling components into higher-rank programs reduces the error on complex queries.

We identify two future research directions. First, approximate inference is orthogonal to our factorizations and should increase the achievable rank. Second, it remains open how low-rank factorizations interact with logic programming concepts such as recursion and negation.

\newpage
\section*{Acknowledgments}
This project has received funding from the European Research Council (ERC) under the European Union's Horizon Europe research and innovation programme grant no.  101142702 (DeepLog) and the Flemish Government (AI Research Program). LDR also received funding from the Wallenberg AI, Autonomous Systems and Software Program (WASP) funded by the Knut and Alice Wallenberg Foundation.

\bibliography{aaai2027}

\appendix

\newpage
\onecolumn
\section{Experimental Details}
This appendix provides the details needed to reproduce our experiments. We repeat every experiment with ten random seeds (0 through 9) and report the mean, except for the OBDD construction experiment, as the OBDD size is deterministic. The experiments on the large uncertain knowledge graphs PPI5k and CN15k ran on a machine with 24 Intel Xeon Silver 4214 CPU cores (2.20 GHz) and 128 GB of RAM. All others ran on a MacBook Pro M3 with 16 GB of unified memory.

\subsection{OBDD Construction} For the OBDD construction experiment, we use a synthetic knowledge graph with three relations $\mathsf{r}$, $\mathsf{s}$ and $\mathsf{t}$ over a domain of constants $\mathsf{c}_1,\dots,\mathsf{c}_{\lvert \dom \rvert}$. We run three sweeps. The first two vary the domain size at fixed rank $r=1$, with $\lvert\dom\rvert \in \{2, 4, 6, \dots, 16\}$ and $\lvert\dom\rvert \in \{2^1, 2^2, 2^3, \dots, 2^{21}\}$. The third varies the rank $r \in \{1,\dots,8\}$ at fixed domain size $\lvert\dom\rvert = 10$. The baseline compiles the query formulas over these relations into an OBDD using CUDD, mimicking inference in probabilistic Datalog. For the LoRaLog programs, we do the same following our inference approach. For each (method, query) pair, we record the node count, construction time and peak memory usage during construction. We stop a run after one hour or when CUDD runs out of memory and then skip that pair for all larger sweep values.

\subsection{Expressivity}

We first describe how we evaluate on simple and complex queries and then give the training details per knowledge graph.

\vspace{-0.5\baselineskip}
\paragraph{Simple Queries.} On simple queries ($\queryatom \in \facts$), we measure how well the program reconstructs the facts it was trained on. For the Example and Countries knowledge graphs, we evaluate on all facts under the closed-world assumption. For the larger PPI5k and CN15k graphs, we evaluate on all labeled facts and pair each of them with one negative fact that has a uniformly sampled tail. These negative facts are fixed across seeds.

\vspace{-0.5\baselineskip}
\paragraph{Complex Queries.} To evaluate on complex queries ($\queryatom \in \base \setminus \facts$), we sample patterns without repetition. A pattern fixes all relations and constants of a query except its last argument, the tail. We only keep patterns for which at least one tail satisfies the query with non-zero probability and at least one tail does not. For each query type, we generate 1000 patterns and draw one tail of each kind, which gives 2000 queries. We compute their exact probabilities on the labeled knowledge graph, thresholded at 0.5 for AP. As this is infeasible for the $\#P$-hard queries, we binarize the graph for those to get binary labels and report only AP. For the Example knowledge graph, we evaluate on all queries.

\vspace{-0.5\baselineskip}
\paragraph{Example.} The Example knowledge graph contains two relations $\mathsf{knows}$ and $\mathsf{likes}$ over the four constants $\{\mathsf{a},\mathsf{b},\mathsf{c},\mathsf{d}\}$, as shown in Figure \ref{fig:knows_likes}. We train on all ground facts of both relations with learning rate $1$ for $2000$ steps, using the binary cross-entropy loss. We vary both the rank $r \in \{1,2,3\}$ and the number of components $k \in \{1,2,3\}$.

\vspace{-0.5\baselineskip}
\paragraph{Countries.} The Countries knowledge graph contains two Boolean relations $\mathsf{locatedIn}$ and $\mathsf{neighborOf}$. We train on all true and false facts with learning rate $0.1$ for $2500$ steps, using the binary cross-entropy loss and ensembles of $k \in \{20, 40, 80\}$ components. We add an $L_1$ regularizer with weight $\lambda = 0.1$ that pushes the $L_1$ norm of every factor-matrix column above one. Without it, extra components stay unused and do not improve accuracy.

\vspace{-0.5\baselineskip}
\paragraph{PPI5k and CN15k.} For the two uncertain knowledge graphs, we train on all labeled facts provided by \citet{chen2019ukge}. At each step, we also sample $128$ negative facts with a uniformly random tail for every labeled fact and give them probability $0$. We train with learning rate $0.05$ for $10\,000$ steps, using ensembles of $k \in \{200, 400, 800\}$ components. For PPI5k, we use the balanced binary cross-entropy loss and the same $L_1$ regularizer as for Countries, with weight $\lambda = 0.1$. For CN15k, we use the unweighted binary cross-entropy loss without regularization.

\section{Additional Experimental Results}

We now discuss some additional experiments that complement the evaluation of our theoretical results in the main text. 

\begin{figure}[p]
    \centering\includegraphics[width=0.48\linewidth]{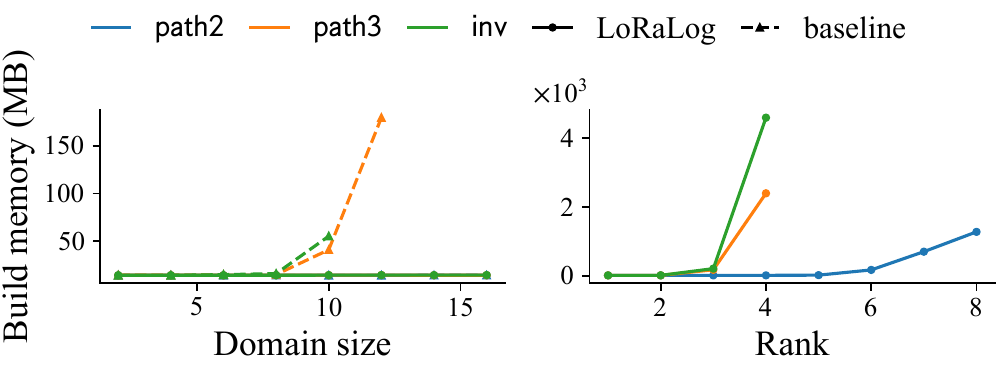}\vspace{8pt}

    \includegraphics[width=0.24\linewidth]{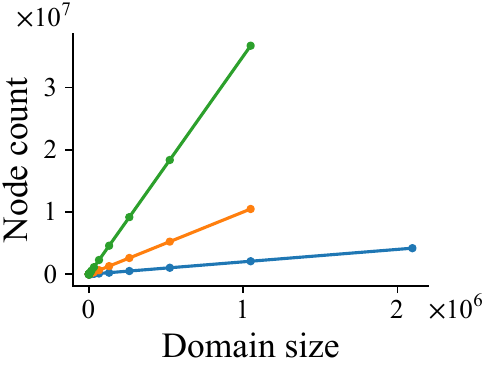}
    \includegraphics[width=0.24\linewidth]{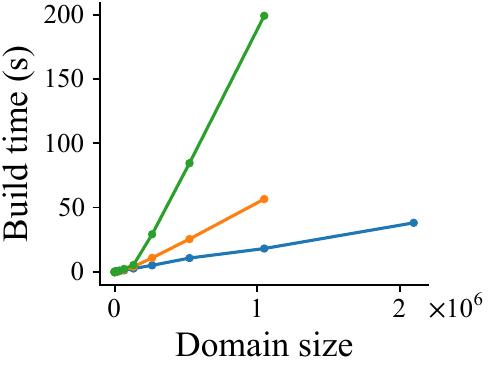}\hspace{0.01\linewidth}
    \includegraphics[width=0.24\linewidth]{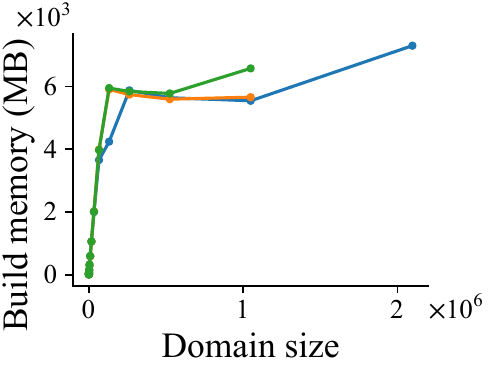}
    \caption{(Top) The peak memory usage during the construction of the OBDDs shown in Figure \ref{fig:synthetic}. (Bottom) The node count, construction time and peak memory usage of the OBDD for a rank-$1$ LoRaLog program for increasing domain size. This experiment was run on a single seed. The number of nodes in the OBDD is linear in the domain size but grows quickly in the rank, while the construction time is bounded quadratically in the domain size in correspondence with Theorems \ref{thm:linear_loralog} and \ref{thm:quadratic_construction}.}
    \label{fig:obdd_additional}
\end{figure}

Figure \ref{fig:obdd_additional} (top) shows the peak memory usage during the construction of the OBDDs from Figure \ref{fig:synthetic}. Figure \ref{fig:obdd_additional} (bottom) shows the node count, construction time and peak memory usage of the OBDDs of a rank-$1$ LoRaLog program for the queries $\mathsf{path2}$, $\mathsf{path3}$ and $\mathsf{inv}$ for the larger domain size sweep. Even for the $\#P$-hard queries $\mathsf{path3}$ and $\mathsf{inv}$, LoRaLog scales to domain sizes of $\sim$1 million constants, where the baseline in Figure \ref{fig:synthetic} only reached a domain size of 10 or 12 on the same hardware. The OBDD size is linear in the domain size and the construction cost is bounded quadratically in correspondence with Theorems \ref{thm:linear_loralog} and \ref{thm:quadratic_construction}. The limiting factor for LoRaLog is the memory limit of the device used, not the construction time.

Table \ref{tab:comp_full} extends Table \ref{tab:comp} with AP. It shows the quality of the marginals computed by noisy-or and average ensembles of rank-$1$ LoRaLog programs for complex queries and confirms our conclusions. Errors of noisy-or ensembles correlate with queries that require probability mass on high-rank worlds, in line with Theorem \ref{thm:ineq_nor_avg}. On these queries, the average ensemble sometimes performs better. To explain this, Table \ref{tab:mse_split} splits the MSE for Example and Countries from Tables \ref{tab:comp} and \ref{tab:comp_full} into queries that are derivable from the labeled facts with non-zero probability and queries that are not. The error of noisy-or ensembles comes almost exclusively from derivable queries, which confirms that it is due to the underestimation described in the discussion of Theorem \ref{thm:ineq_nor_avg}. For the same ensemble, the average aggregator always gives a less tight lower bound. When it achieves a better MSE, its approximation must therefore counteract this underestimation. Table \ref{tab:rank_example} evaluates higher-rank LoRaLog programs on the Example knowledge graph. Increasing the rank reduces both expressivity limitations described in Theorems \ref{thm:equivalence} and \ref{thm:marginal_polytope}.

\newpage

\begin{table}[p]
\small
    \centering
\begin{tabular}{ll cccc cccccc}
\toprule
  &   & \multicolumn{4}{c}{MSE} & \multicolumn{6}{c}{AP} \\
\cmidrule(lr){3-6} \cmidrule(lr){7-12}
Aggregator & Dataset & symm & inter & union & path2 & symm & inter & union & path2 & path3 & inv \\
\midrule
\multirow{4}{*}{average} & Example & 0.058 & 0.043 & 0.037 & 0.123 & 1.000 & 0.947 & 0.998 & 0.994 & 1.000 & 1.000 \\
 & Countries & 0.340 & 0.378 & 0.348 & 0.437 & 0.992 & 0.988 & 0.991 & 0.956 & 0.942 & 0.983 \\
 & PPI5k & 0.041 & 0.005 & 0.022 & 0.070 & 0.869 & 0.833 & 0.814 & 0.566 & 0.869 & 0.900 \\
 & CN15k & 0.196 & 0.145 & 0.203 & 0.126 & 0.822 & 0.847 & 0.896 & 0.679 & -- & -- \\
\midrule
\multirow{4}{*}{noisy-or} & Example & 0.000 & 0.091 & 0.001 & 0.239 & 1.000 & 0.888 & 1.000 & 0.991 & 1.000 & 1.000 \\
 & Countries & 0.013 & 0.122 & 0.036 & 0.426 & 1.000 & 0.997 & 0.999 & 0.884 & 0.791 & 0.967 \\
 & PPI5k & 0.004 & 0.023 & 0.005 & 0.140 & 0.993 & 0.297 & 0.919 & 0.455 & 0.726 & 0.860 \\
 & CN15k & 0.008 & 0.134 & 0.007 & 0.137 & 0.990 & 0.696 & 0.997 & 0.615 & -- & -- \\
\bottomrule
\end{tabular}
    \addtocounter{table}{1}
    \caption{Quality of the marginals computed by noisy-or and average ensembles of rank-$1$ LoRaLog programs for complex queries as reported in Table \ref{tab:comp}, but including AP. The symbol $-$ indicates the evaluation exceeded our computational budget.}
    \label{tab:comp_full}
\end{table}

\begin{table}[p]
\small
    \centering
    \begin{tabular}{ll cccc cccc}
    \toprule
      &   & \multicolumn{4}{c}{MSE (y>0)} & \multicolumn{4}{c}{MSE (y=0)} \\
    \cmidrule(lr){3-6} \cmidrule(lr){7-10}
    Aggregator & Dataset & symm & inter & union & path2 & symm & inter & union & path2 \\
    \midrule
    \multirow{2}{*}{average} & Example & 0.052 & 0.042 & 0.034 & 0.123 & 0.098 & 0.048 & 0.105 & -- \\
     & Countries & 0.680 & 0.755 & 0.696 & 0.875 & 0.001 & 0.000 & 0.000 & 0.000 \\
     \midrule
    \multirow{2}{*}{noisy-or} & Example & 0.000 & 0.117 & 0.001 & 0.239 & 0.000 & 0.000 & 0.000 & -- \\
     & Countries & 0.022 & 0.243 & 0.070 & 0.852 & 0.003 & 0.001 & 0.002 & 0.000 \\
    \bottomrule
    \end{tabular}
    \caption{MSE on complex queries as reported in Table \ref{tab:comp} split across the queries that are derivable from the labeled facts (y>0), and the queries that are never derivable (y=0). As there are no $\mathsf{path2}$ queries that are not derivable on the example relations, its MSE (y=0) is undefined.}
    \label{tab:mse_split}
\end{table}

\begin{table}[p]
\small
    \centering
    \begin{tabular}{l cccc cccccc}
    \toprule
    \multicolumn{1}{l}{Example} & \multicolumn{4}{c}{MSE} & \multicolumn{6}{c}{AP} \\
    \cmidrule(lr){2-5} \cmidrule(lr){6-11}
    Rank & symm & inter & union & path2 & symm & inter & union & path2 & path3 & inv \\
    \midrule
    r=1 & 0.101 & 0.057 & 0.045 & 0.077 & 0.952 & 0.918 & 0.979 & 0.998 & 1.000 & 1.000 \\
    r=2 & 0.002 & 0.007 & 0.004 & 0.014 & 1.000 & 0.998 & 1.000 & 1.000 & 1.000 & 1.000 \\
    r=3 & 0.000 & 0.001 & 0.001 & 0.005 & 1.000 & 1.000 & 1.000 & 1.000 & 1.000 & 1.000 \\
    \bottomrule
    \end{tabular}
    \caption{Quality of the marginals computed for complex queries by LoRaLog programs of increasing rank trained on the Example dataset.}
    \label{tab:rank_example}
\end{table}

\clearpage
\section{Omitted Proofs and Definitions}
In this appendix, we present the omitted proofs from the main text. We first restate some known results that are preliminary to the proofs. 

\paragraph{OBDD.}
Binary Decision Diagrams (BDDs) represent Boolean formulas as directed acyclic graphs where each internal node is labeled with a variable and has two outgoing edges, one where that variable is chosen to be false and one where it is true. The leaves are labeled with true or false. For Ordered BDDs (OBDDs) \citep{bryant1986obbds}, the order in which variables appear along a path down the graph is fixed. The size of an OBDD equals the number of nodes in the graph. The width of an OBDD at level $l$ is the number of distinct subformulas after checking $l$ variables. The width of an OBDD is the maximum width at any level. The depth of an OBDD is bounded by the number of variables $\lvert\facts\rvert$, so the size of an OBDD with width $w$ is at most $\lvert\facts\rvert w$. Combining two OBDDs with an arbitrary Boolean operation is called an APPLY-operation and results in a new OBDD. Calling APPLY on two OBDDs of widths $w_1$, $w_2$ and sizes $s_1$, $s_2$ that have the same variable ordering results in an OBDD with width at most $w_1w_2$ \citep[Lemma 4.4]{wegener2004bdddesign, jha2011kcmeetsdb} and can be done in time $\mathcal{O}(s_1s_2)$ \citep{bryant1986obbds, sieling1993reduction}.

\paragraph{Ranking.} Assume the domain is ordered. Following \citet{suciu2022probabilistic_dbs} and \citet{jha2011kcmeetsdb}, a UCQ is ranked if no atom contains a constant and each of its conjunctive queries remains satisfiable after adding $X < Y$ for every pair of variables such that $X$ occurs before $Y$ in some atom. Every UCQ can be rewritten into an equivalent ranked UCQ over new relations that partition the original relations. This does not change the weighted model count and the time it takes depends only on the query size \citep{suciu2022probabilistic_dbs, dalvi2013dichotomyucq}.

In LoRaLog, if a query is ranked before grounding its latent variables, it can be ranked again after grounding by simply replacing each atom $\factorrell{n}{}(\mathsf{X},\mathsf{i})$ with $\mathsf{i} \in \ldom$ with a
unary atom $\factorrell{n,\mathsf{i}}{}(\mathsf{X})$ over the fresh predicate $\factorrell{n,\mathsf{i}}{}$.

\begin{example}
Consider the query $\mathsf{knows(X,Y), knows(Y,Z)}$. After factorization, writing
$\factorrell{n}{}$ for $\factorrell{n}{\mathsf{knows}}$, it becomes
\begin{equation*}
    \mathsf{f_1(X,I), f_2(Y,I), f_1(Y,J), f_2(Z,J)},
\end{equation*}
which is ranked: it contains no constants, and the constraints $\mathsf{X<I}$, $\mathsf{Y<I}$,
$\mathsf{Y<J}$ and $\mathsf{Z<J}$ are jointly satisfiable. Grounding the latent variables
$\mathsf{I}$ and $\mathsf{J}$ yields
\begin{equation*}
    \bigvee_{\mathsf{i},\mathsf{j} \in \ldom} \mathsf{f_1(X,i), f_2(Y,i), f_1(Y,j), f_2(Z,j)},
\end{equation*}
which is ranked again after renaming each $\mathsf{f}_n(\cdot,\mathsf{i})$ to a unary predicate
$\mathsf{f}_{n,\mathsf{i}}$:
\begin{equation*}
    \bigvee_{\mathsf{i},\mathsf{j} \in \ldom} \mathsf{f_{1,i}(X), f_{2,i}(Y), f_{1,j}(Y), f_{2,j}(Z)}.
\end{equation*}
\end{example}
\paragraph{Inversion-free UCQs.}
A ranked UCQ $\varphi$ following the grammar of Equation \ref{eq:ucq_grammar} is \emph{hierarchical} if every variable occurs in all atoms in its scope. Let $\pi^{L}$ for every atom $L(x_1, \dots, x_k)$ of a hierarchical UCQ be the permutation mapping the $k$ variables to the nesting order of the quantifiers for $x_1, \dots, x_k$. A UCQ $\varphi$ is \emph{inversion-free} if it is hierarchical and if, for any two atoms $L_1$ and $L_2$ in $\varphi$ that share a predicate, the permutations $\pi^{L_1}$ and $\pi^{L_2}$ are the same. 

\begin{theorem} \citep[Prop. 4.5]{jha2011kcmeetsdb} \label{thm:if_obdd}
Let $\varphi$ be an inversion-free UCQ with $g$ atoms over $\lvert \facts \rvert$ probabilistic facts. Then $\varphi$ can be represented with an OBDD of size $\mathcal{O}(\lvert \facts \rvert 2^g)$.
\end{theorem}

Using this property and the properties of OBDDs that we restated in the previous section, we can show the theorem below.

\begin{theorem} \label{thm:quadratic_construction}
    Let $\varphi$ be an inversion-free UCQ with $g$ atoms over $\lvert\facts\rvert$ probabilistic facts. The cost of constructing an OBDD representing $\varphi$ is in $\mathcal{O}(\lvert\facts\rvert^22^g)$.  
\end{theorem}
\begin{proof}
    By the proof of \citet[Prop.~4.5]{jha2011kcmeetsdb}, $\varphi$ can be compiled into an OBDD of depth $\lvert\facts\rvert$ using $g-1$ APPLY operations, one for each $\land$ or $\lor$. Any intermediate OBDD over $k$ atoms has width at most $2^k$. This is because a single atom has width $2$, APPLY at most multiplies widths, and eliminating existentials does not increase the width. By \citet{bryant1986obbds, sieling1993reduction}, an APPLY between OBDDs over $a$ and $b$ atoms therefore costs at most $C\,2^{a+b}$, where $C = c\lvert\facts\rvert^2$ and $c$ is the constant of the APPLY algorithm.

    We show by induction on $g$ that the APPLY operations cost at most $C(2^{g+1}-4)$ in total, whatever their order. For $g = 1$, no APPLY is needed. For $g > 1$, the final APPLY combines subexpressions with $a$ and $b$ atoms, where $a + b = g$, and costs $C\,2^{g}$. By induction, building its two inputs costs at most $C(2^{a+1} + 2^{b+1} - 8) \leq C(2^{g} - 4)$, so the final APPLY bounds all the work below it. The total is thus at most $C(2^{g+1}-4) \in \mathcal{O}(\lvert\facts\rvert^2 2^g)$.

    Finally, each existential elimination takes time linear in the size of the OBDD it is applied to, which is at most $\lvert\facts\rvert 2^g$. For a fixed query, there is a constant number of eliminations, so they add only $\mathcal{O}(\lvert\facts\rvert 2^g)$.
\end{proof}

This puts Theorem \ref{thm:linear_loralog} into perspective. That theorem shows that the OBDD for any query over a LoRaLog program has size linear in the domain size. Since the weighted model count can be computed in time linear in the size of an OBDD, inference is then also linear in the domain size. Theorem \ref{thm:quadratic_construction} now shows that constructing this OBDD may still take time quadratic in the number of facts and hence in the domain size. However, this cost can be amortized by reusing the OBDD, which is the standard approach in knowledge compilation \citep{darwiche2002knowledge_compilation_map}. 

Reuse is particularly useful in our setting, for three reasons. First, the dataset is evaluated many times during learning, so the OBDDs only need to be constructed in the first pass. Second, query atoms with the same predicate often share the same structure. For example, the OBDD for $\mathsf{p3}(\mathsf{a},\mathsf{b})$ in Program \ref{program:likes} can also be used for $\mathsf{p3}(\mathsf{b},\mathsf{a})$. To do so, we swap the weights of the facts in $\facts_r$ that contain $\mathsf{a}$ with those of the corresponding facts that contain $\mathsf{b}$. Third, all programs in an ensemble share the same structure, so the same OBDD can be reused across the ensemble.

\subsection{Low-Rank Probabilistic Datalog}
Before proving the two theorems from the section that introduces LoRaLog, we show that Equations \ref{eq:prr_query} and \ref{eq:prr_world}, restated below, follow from Definition \ref{def:loralog}.
\prrdefinition*
Every world $\world_r$ induces exactly one world $\world \subseteq \facts$ and the predicates in $\facts$ appear only in the heads of $\rules_f$, not in those of $\rules$. The marginal probability in Definition \ref{def:loralog} can therefore be rewritten as
\begin{equation}\label{eq:intermediate}
    \Prob_r(\queryatom) = \smashoperator[l]{\sum_{\world_r \subseteq \facts_r}}\sum_{\world \subseteq \facts}~ \llbracket \world = \model(\world_r \cup \rules_f) \cap \facts \rrbracket \llbracket \world \cup \rules \models \queryatom \rrbracket \Prob(\world_r).
\end{equation}
Grouping together the worlds $\world_r$ that induce the same $\world$ then gives Equations \ref{eq:prr_query} and \ref{eq:prr_world}.

\linearun*
\begin{proof}
    Recall that $\lvert\varphi\rvert$ is the number of atoms of $\varphi$ after ranking and conversion to DNF, which we call $\varphi'$. After this rewriting, every atom is unary or contains no variables. Pushing the existential quantifiers inwards then makes the scope of each variable contain only the atoms in which it occurs, making $\varphi'$ hierarchical. Moreover, the permutation $\pi^L$ of an atom with at most one variable is trivially the identity, so atoms that share a predicate agree on it. Hence, $\varphi'$ is inversion-free and Theorem \ref{thm:if_obdd} applies with $g = \lvert\varphi\rvert$.
\end{proof}

\linearloralog*
\begin{proof}
Let $\program_r = (\facts_r, \rules_f, p_{\facts_r}, \facts, \rules)$ be the rank-$r$ LoRaLog program over domain $\dom$ and latent domain $\ldom$.
Since we use the fragment of Datalog equivalent to UCQs, $\varphi_{\queryatom}$ can be written as a ranked UCQ in DNF over the facts in $\facts_r$, which we call $\varphi_{\queryatom}'$. For a fixed set of predicates $\mathrm{Pred}(\facts)$, we have $\lvert\facts_r\rvert \in \mathcal{O}(r\lvert\dom\rvert)$, as $\facts_r$ contains one fact per domain element and latent domain element for each argument position of each predicate. Grounding the latent variables in $\varphi_{\queryatom}'$ results in a UCQ in DNF where every atom contains at most one variable. As each disjunct contains at most $v$ distinct latent variables, it is replaced by at most $r^{v}$ disjuncts of the same size, so the total number of atoms after grounding is at most $r^{v}\lvert\varphi_{\queryatom}\rvert$. Reranking after grounding does not change this number, since the latent constants can be absorbed into the predicate names without splitting any atom. The theorem follows from Theorem \ref{thm:linearun}.
\end{proof}

\subsection{Expressivity of LoRaLog}

Next, we prove the two expressivity limitations.

\equivalence*
\begin{proof}
    We first show that worlds of rank higher than $r$ have probability zero. Let $\world \subseteq \facts$ be an induced world that is not in $\mathrm{rank}_r(\facts)$. By definition, at least one relation in $\world$ has no rank-$r$ Boolean CP factorization, so no world $\world_r \subseteq \facts_r$ induces $\world$. Equation \ref{eq:prr_world} then gives $\Prob_r(\world) = 0$. Hence, only worlds in $\mathrm{rank}_r(\facts)$ contribute to the sum in Equation \ref{eq:prr_query}. For any query atom $\queryatom$, this sum therefore reduces to
    \begin{equation*}
        \Prob_r(\queryatom) = \sum_{\world \in \mathrm{Mod}(\queryatom) \cap \mathrm{rank}_r(\facts)} \Prob_r(\world).
    \end{equation*}

    This expression depends on $\queryatom$ only through the set $\mathrm{Mod}(\queryatom) \cap \mathrm{rank}_r(\facts)$. By assumption, this set is the same for $\queryatom$ and $\mathsf{s}$, so $\Prob_r(\queryatom) = \Prob_r(\mathsf{s})$.
\end{proof}

\marginalpolytope*
\begin{proof}
    We construct a combination of marginals that $\program_r$ cannot express. Let $\world' \subseteq \facts$ be an induced world that is not in $\mathrm{rank}_r(\facts)$. Consider the marginals $\Prob_r(\fact) = 1$ for all $\fact \in \world'$ and $\Prob_r(\fact) = 0$ for all $\fact \in \facts \setminus \world'$.

    Suppose that $\program_r$ expresses these marginals. Then every induced world with non-zero probability contains all facts in $\world'$ and no other facts. The only such world is $\world'$ itself, so $\Prob_r(\world') = 1$. However, by definition of $\mathrm{rank}_r(\facts)$, no world $\world_r \subseteq \facts_r$ induces $\world'$. Equation \ref{eq:prr_world} then gives $\Prob_r(\world') = 0$, which is a contradiction.
\end{proof}

\subsection{Ensembles of LoRaLog Programs}

Finally, we prove the theorems concerning ensembles of LoRaLog programs.

\polytopeavg*
\begin{proof}
    We use the same combination of marginals as in the proof of Theorem \ref{thm:marginal_polytope}. Let $\world' \subseteq \facts$ be an induced world that is not in $\mathrm{rank}_r(\facts)$. Consider the marginals $\Prob^k_{r,\mathrm{avg}}(\fact) = 1$ for all $\fact \in \world'$ and $\Prob^k_{r,\mathrm{avg}}(\fact) = 0$ for all $\fact \in \facts \setminus \world'$. An average of values in $[0,1]$ equals $1$ only if all values are $1$, and equals $0$ only if all values are $0$. Every program in the ensemble must therefore express these same marginals. By the proof of Theorem \ref{thm:marginal_polytope}, no rank-$r$ LoRaLog program can do so.
\end{proof}

For the other two theorems, we write $\world_r \models \queryatom$ as shorthand for $\world_r \cup \rules_f \cup \rules \models \queryatom$, where $\world_r \subseteq \facts_r$ is a world of a rank-$r$ LoRaLog program. For a rank-$rk$ program, Definition \ref{def:loralog} then becomes
\begin{equation} \label{eq:rewritten_rk}
    \Prob_{rk}(\queryatom) = \sum_{\world_{rk} \subseteq \facts_{rk}} \llbracket \world_{rk} \models \queryatom \rrbracket \Prob(\world_{rk}).
\end{equation}
In a pooled program, the sets $\facts^{(j)}_r$ are disjoint. Every \emph{pooled} world $\world_{rk} \subseteq \facts_{rk}$ can therefore be written uniquely as $\world_{rk} = \cup_j \world^{(j)}_r$ with $\world^{(j)}_r \subseteq \facts^{(j)}_r$. We use this notation in the rest of this section.

Next, we prove that the marginal probability of $\queryatom$ computed by a noisy-or ensemble is the total probability of all pooled worlds for which at least one $\world^{(j)}_r$ entails $\queryatom$.

\begin{lemma}\label{lemma:norrewrite}
    Let $\program^k_{r,\mathrm{n\text{-}or}}$ be an ensemble of $k$ rank-$r$ LoRaLog programs with a noisy-or aggregator and $\program_{rk}$ its pooled program. For any query atom $\queryatom \in \base$ it holds that
    \begin{equation*}
        \Prob^k_{r,\mathrm{n\text{-}or}}(\queryatom) = \sum_{\world_{rk} \subseteq \facts_{rk}} \llbracket \exists j : \world^{(j)}_r \models \queryatom \rrbracket \Prob(\world_{rk}).
    \end{equation*}
\end{lemma}
\begin{proof}
    The right-hand side is the probability that at least one $\world^{(j)}_r$ entails $\queryatom$ when $\world_{rk}$ is sampled from the pooled program. All facts are independent and the sets $\facts^{(j)}_r$ are disjoint, so the worlds $\world^{(j)}_r$ are independent and each is distributed as in the $j$th program. Hence, $\world^{(j)}_r$ entails $\queryatom$ with probability $\Prob^{(j)}_r(\queryatom)$ and no $\world^{(j)}_r$ entails $\queryatom$ with probability $\prod^k_{j=1}(1 - \Prob^{(j)}_r(\queryatom))$. At least one of them therefore entails $\queryatom$ with probability $1 - \prod^k_{j=1}(1 - \Prob^{(j)}_r(\queryatom))$, which is $\Prob^k_{r,\mathrm{n\text{-}or}}(\queryatom)$ by Definition \ref{def:ensemble}.
\end{proof}

\equalnor*
\begin{proof}
    Let $\queryatom \in \facts$. By Equation \ref{eq:rewritten_rk} and Lemma \ref{lemma:norrewrite}, it suffices to show that $\world_{rk} \models \queryatom$ if and only if $\exists j : \world^{(j)}_r \models \queryatom$. Predicates in $\facts$ do not occur in the heads of $\rules$, so $\queryatom$ can only be derived by the ground factorization rules with head $\queryatom$. There is one such rule for each latent constant, and $\world_{rk} \models \queryatom$ if and only if $\world_{rk}$ contains all body facts of at least one of them.

    Each latent constant belongs to exactly one program, so the body facts of each rule are all in the same $\facts^{(j)}_r$. Hence, $\world_{rk}$ contains all body facts of a rule if and only if the corresponding $\world^{(j)}_r$ does. It follows that $\world_{rk} \models \queryatom$ if and only if $\exists j : \world^{(j)}_r \models \queryatom$.
\end{proof}

\ineqnoravg*
\begin{proof}
    For the first inequality, note that the rules contain no negation and $\world^{(j)}_r \subseteq \world_{rk}$. Hence, if $\world^{(j)}_r \models \queryatom$ for some $j$, then also $\world_{rk} \models \queryatom$. This means that $\llbracket \world_{rk} \models \queryatom \rrbracket \geq \llbracket \exists j : \world^{(j)}_r \models \queryatom \rrbracket$ for every pooled world $\world_{rk}$, so
    \begin{equation*}
        \Prob_{rk}(\queryatom) = \sum_{\world_{rk} \subseteq \facts_{rk}} \llbracket \world_{rk} \models \queryatom \rrbracket \Prob(\world_{rk}) \geq \sum_{\world_{rk} \subseteq \facts_{rk}} \llbracket \exists j : \world^{(j)}_r \models \queryatom \rrbracket \Prob(\world_{rk}) = \Prob^k_{r,\mathrm{n\text{-}or}}(\queryatom),
    \end{equation*}
    where the first equality is Equation \ref{eq:rewritten_rk} and the last is Lemma \ref{lemma:norrewrite}.

    For the second inequality, write $x_j = \Prob^{(j)}_r(\queryatom)$ and $m = \max(x_1, \dots, x_k)$. We show that
    \begin{equation*}
        \mathrm{n\text{-}or}(x_1, \dots, x_k) = 1 - \prod^k_{j=1}(1 - x_j) \geq m \geq \frac{1}{k}\sum^k_{j=1} x_j = \mathrm{avg}(x_1, \dots, x_k).
    \end{equation*}
    Every factor $1 - x_j$ lies in $[0,1]$, so the product is at most its smallest factor $1 - m$, which gives the left inequality. The right inequality holds because $x_j \leq m$ for every $j$. The noisy-or and the average are equal only if both equal $m$. For the average, this requires that all $x_j$ share the same value $c = m$. For the noisy-or, it then requires $1 - (1-c)^k = c$, which holds only for $k = 1$, $c = 0$ or $c = 1$.
\end{proof}

\end{document}